\documentclass[a4paper,11pt]{article}

\usepackage[utf8]{inputenc} 
\usepackage{amsmath, amssymb} 
\usepackage{graphicx} 
\usepackage{multirow}
\usepackage{hyperref} 
\usepackage{geometry} 
\usepackage{algorithm} 
\usepackage[noend]{algpseudocode} 
\usepackage{cite} 
\usepackage[dvipsnames]{xcolor}
\usepackage{booktabs}

\usepackage{authblk}

\newcounter{suppnote}
\renewcommand{\thesuppnote}{\arabic{suppnote}}

\title{
Learning to forecast time series independently of the observer
}

\author[1]{Divyansh Gupta\thanks{These authors contributed equally and listed in alphabetical order.}}
\author[1]{Robert L. Peach\textsuperscript{$\ast$}}
\author[1]{Adam Gosztolai\thanks{Correspondence: adam.gosztolai@meduniwien.ac.at}}

\affil[1]{Institute of Artificial Intelligence, Medical University of Vienna, Vienna, Austria}
\date{}

\begin{document}

\maketitle

\vspace{-1cm}

\begin{abstract}
Complex spatiotemporal patterns in nature often settle onto attractors, leaving an imprint on many system variables.
To forecast unseen patterns, current dynamical systems and machine learning models are trained on large, diverse datasets, fine-tuned or given large contexts during inference.
Here we introduce observation equivariance, a novel generalisation principle for forecasting models.
Observation-equivariant models are symmetric with respect to changes to the observed variables of an underlying attractor and whose predictions, in turn, transform consistently under changes to unseen variables.
We implement this principle in DMDFormer, a transformer architecture that generalises dynamical mode decomposition through learning coordinate-free parameters from a single time-series observable and using a short context during inference to adapt to other nonlinearly related observables.
Through extensive experiments across broad classes of synthetic and real-world systems with fixed points, limit cycles and chaotic dynamics, DMDFormer accurately forecasts zero-shot unseen system variables, measurement modalities and entirely different system instances with the same underlying dynamics.
On neural recordings, it forecasts activity in unseen neurons and animals performing the same task, and a second model trained on a physiological marker or arousal state in mice forecasts widefield brain activity and brain blood oxygenation in other animals, all without retraining.
These results establish attractor dynamics as a basis for training forecasting models, and observation equivariance as a principle for generalising them across observables and systems.
\end{abstract}

The complex spatiotemporal patterns we see in nature are often orchestrated by comparatively simple, low-dimensional dynamical processes that we can not observe.
For example, physiological processes in our bodies are coupled to haemodynamic changes and neural activity in the brain \cite{Raut25}.
Other examples span across scientific disciplines: the irregular outbreaks of epidemics \cite{Sugihara1990}, or the highly heterogeneous neural activity patterns across animals engaging in the same task \cite{khona2022,Safaie2023,gosztolai2025} all tend to be driven by simple recurrent latent dynamics.
Complex patterns arising from simple latent processes are consistent with the dynamics settling onto an attractor, a set of system states which persist for a long time, such as a fixed point, a limit cycle or a chaotic attractor, and couple a vast number of degrees of freedom.
Yet, attractor states are only available through the imprints they leave on the particulars of the observation: the choice of state variables, feature representations, sensors and modalities.
Because of this entanglement of latent states and observations, forecasting unseen observations has been a longstanding problem in time-series modelling \cite{Sugihara1990}.
This problem persists in modern machine learning research, as an unseen observable can lie far out of distribution even when governed by the same attractor.

Current time series forecasting models can achieve strong forecast performance on unseen observables, but their underlying generalisation mechanisms remain unclear.
On the one hand, they are pretrained on vast, diverse datasets such that a new observable is within the statistical distribution of the training data \cite{nie2023,gruver2023,ansari2024,hammer2025,lai2025,Zhang2026parroting,bao2026}.
On the other hand, these models learn 'in-context' using long sequences provided during inference, which allows forecasting by repeating patterns within the context, known as parroting \cite{Zhang2026parroting}, or learning a new dynamical system at inference, ignoring the prior \cite{bao2026}.
Yet, current deep networks are still prone to learning 'shortcuts' that hold within the training distribution but not beyond it \cite{geirhos2020}.
The attractor structure of dynamics offers a generalisation mechanism not exploited by current foundation models that we call observation equivariance, whereby the forecasts of a dynamical model covary with the change of observable and thus generalise by symmetry rather than resemblance.

The geometric relationship between observables of a dynamical system makes this principle precise.
Let \(s_t\) denote the state of the system, only accessible through an observable $x_t=g(s_t)\in\mathbb{R}^d$ (Fig.~\ref{figure_1}a) whose evolution can be described by a law fitted to data
\begin{equation}\label{eq:ODE}
    x_{t+1} = f_x(x_t;\,\theta_x).
\end{equation}
As the parameters $\theta_x$ are expressed in coordinates of $x$, Eq.~\ref{eq:ODE} is generally not valid for a different observable $y_t\in\mathbb{R}^{d}$ of the same system (Fig.~\ref{figure_1}a).
However, their evolution laws are related by a nonlinear change of coordinates \(h\), namely (Fig.~\ref{figure_1}b),
\begin{equation}\label{eq:conjugate_ODE}
    y_{t+1} = h\circ f_x\circ h^{-1}(y_t).
\end{equation}
The existence of \(h\) and its inverse follows from attractor reconstruction theory. 
Embedding the observables in delay coordinates, \(x_t\mapsto (x_t,x_{t-k},\dots,x_{t-(m-1)k})\), and likewise for \(y_t\), which stack sufficiently many past samples, their attractors are related by a smooth, invertible change of coordinates \cite{Packard1980,Takens1981}.
Thus \(h\) alters the geometry and statistics of trajectories but not the attractor dynamics, a fact that underlies recent measures of similarity between dynamical systems \cite{ostrow2023,godara2026,gosztolai2025}.
Therefore, a model whose forecasts transform upon mapping its inputs by $h$ would forecast $y_t$ with the same parameters it learnt from $x_t$, without knowing \(h\).

Yet, methods from dynamical systems theory still require estimating \(h\) to generalise to new observables.
Cross-mapping methods \cite{Sugihara2012,Abarbanel1994} that map states between attractors reconstructed from different observables must be fitted to simultaneous measurements of both.
Koopman theory \cite{Koopman1932} instead describes nonlinear dynamics by an infinite-dimensional linear operator that advances every function of the state, and hence in principle is agnostic to the choice of observables.
Its finite-dimensional numerical approximations, however, including dynamical mode decomposition (DMD) and its extensions, represent the operator as a matrix acting on a set of features, or dictionary, which is again tied to the observable \cite{Mezic2005,Brunton2017,Lusch2018,Champion2019,Williams2015}.
An architecture that can re-express finite-dimensional dynamical operators in unseen observable coordinates would thus permit generalising a dynamical prior with the same parameters.

Here we show that an observation-equivariant forecasting model transfers a learnt evolution law to unseen observables of the same attractor, without paired data or any change to its parameters.
Our approach assumes that a nonlinear $h$ is approximately affine over a stretch of the attractor covered by a temporal context (Fig.~\ref{figure_1}b).
We leverage this assumption to construct a transformer architecture, DMDFormer, with novel self-attention mechanisms whose parameters are coordinate-free and encode the learnt attractor dynamics, while a short context during inference projects them onto the coordinate of the new observable.
Our self-attentions are linear dynamical operators that generalise the globally linear matrices of DMD through context dependence, enabling forecasting classes of dynamical systems intractable to DMD, including chaotic attractors and multiple fixed points, whilst retaining the interpretability of linear dynamical systems.
With all parameters fixed, DMDFormer forecasts unseen nonlinear observables of diverse synthetic and real-world systems including events that the context does not contain.
Intriguingly, on hippocampal neural recordings in rats, it forecasts the dynamics of unseen subsets of neurons, even in unseen animals performing the same task.
Further, when trained on time-series of pupil diameter in mice, marking their physiological arousal state, it forecasts other markers of arousal, including widefield neural activity and brain blood oxygenation, even in unseen animals.
Without a change of observable, DMDFormer matches pretrained foundation models on standard benchmarks, whereas upon change of observable it consistently outperforms matched transformers that lack the symmetry.
These results support attractor dynamics and equivariance as design principles for expressive dynamical models that exploit the symmetry between observations of a system to bring out-of-distribution observables within distribution.

\section*{Results}

\subsection*{A symmetry between dynamical observables}

\begin{figure}[tb]
    \centering
    \includegraphics[width=\textwidth]{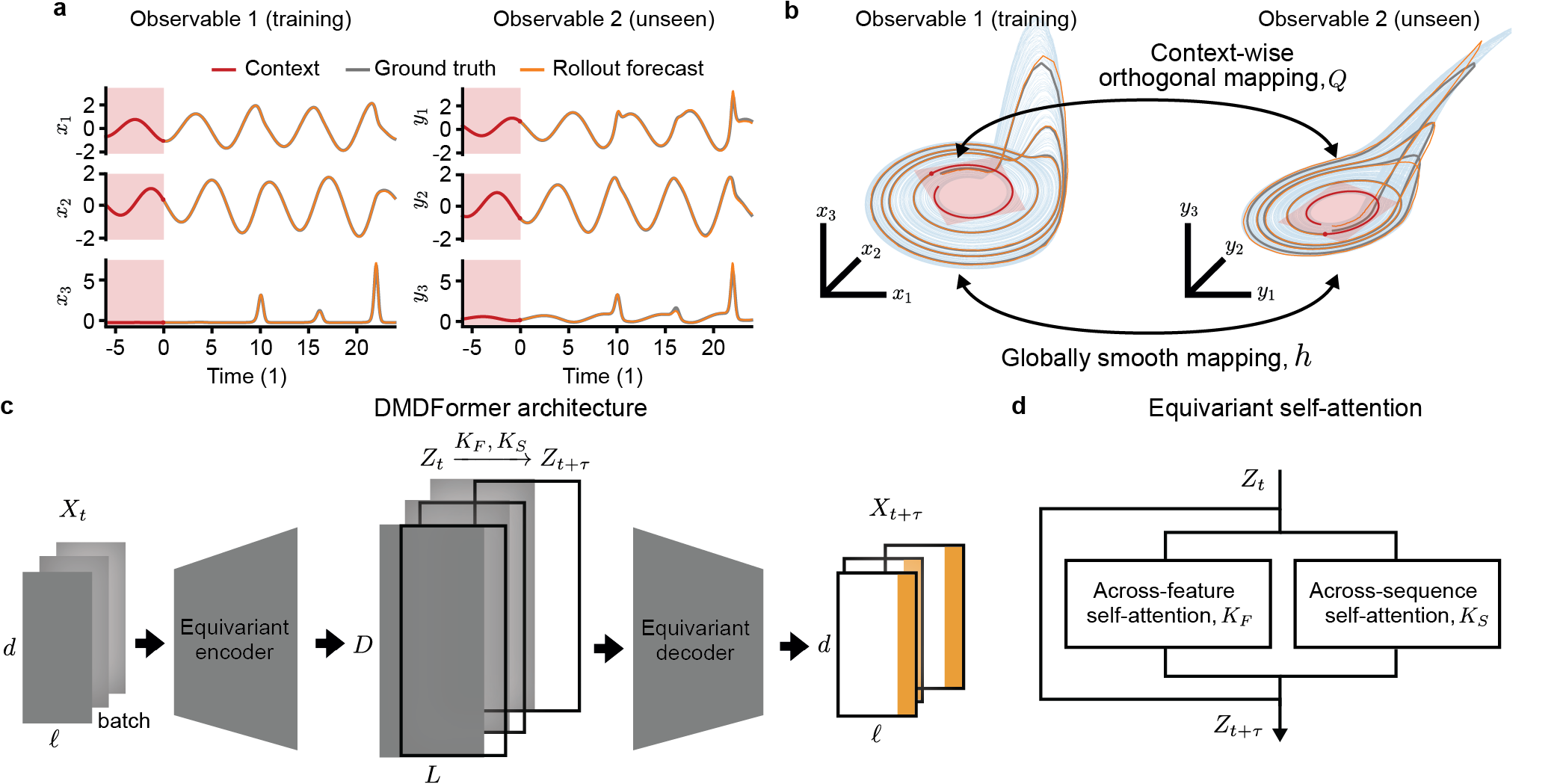}
    \caption{\textbf{Observation equivariance and the DMDFormer architecture.}
    \textbf{a} Forecasts of the Rössler system by DMDFormer, rolled out freely from a context, in the coordinates used for training (observable 1) and in nonlinearly distorted coordinates not used in training, with all parameters fixed. The context (red) spans about one orbit and contains no burst, which originates from the learnt parameters and not from the context.
    \textbf{b} The same trajectories in state space. The two observables are related by a smooth map \(h\). Over the part of the attractor visited within one context, \(h\) is close to an affine map (mapping between red parallelograms), which after normalisation becomes close to an orthogonal matrix \(Q\), a rotation or reflection.
    \textbf{c} Architecture. An encoder maps a context \(X_t\) to an internal representation \(Z_t\), a propagator advances it by a horizon \(\tau\), and a decoder returns the forecast (orange, newly predicted samples).
    \textbf{d} The propagator combines self-attention across features, which rotates with the coordinates, and self-attention across time points, which are unaffected.
    }
    \label{figure_1}
\end{figure}

Our aim is to disentangle the observation-specific dynamics from the observation-invariant latent attractor dynamics generating them.
We assume that each sample $x_t$ constitutes a partial observation of the latent state of the system of dimension \(d\), or \(dm\) when attractor reconstruction is required via delay coordinate embedding.
Our model will take as input a temporal context of $\ell$ most recent samples, $X_t=(x_{t-\ell+1},\ldots,x_t)$, and forecasts $\tau$ steps ahead using the flow map $\hat{X}_{t+\tau}=F^\tau(X_t)$ (Eq. \ref{eq:flow map}, Methods).
As we show below, the context lets a learnt evolution law be re-expressed for a new observable during forecast, without fine-tuning the model.

The property that makes this possible is observation equivariance: mapping the input observable changes its forecast in the same way,
\begin{equation}\label{eq:observationequivariance}
    F^\tau(h(X_t)) = h(F^\tau(X_t))
\end{equation}
where \(h\) is applied sample-by-sample in the context.
A model with this property trained to forecast $X_t$ also forecasts $Y_t=h(X_t)$ with the same parameters.
Equation~\ref{eq:observationequivariance} expresses a symmetry of the dynamics to a change of observable, in other words, the freedom to choose units or axes \cite{Villar2024covariant}, rather than a symmetry of the action of physical systems, of the kind imposed by equivariant neural networks \cite{Bronstein2021gdl,Wang2021symmetry,Finzi2021}.

To turn the abstract symmetry requirement of Eq. \ref{eq:observationequivariance} into an algorithmic constraint, we build on Koopman theory to show (Supplementary Note~\ref{sec:Koopmanexistence}) that one may replace the nonlinear flow map within a context with an infinite-dimensional linear operator \(\mathcal{K}^\tau(X_t)\) that act on observables \(x_t = g(s_t)\) of a hidden state \(s_t\):
\begin{equation}\label{eq:Koopman}
    (\mathcal{K}^\tau(X_t)\, g)(s_t) := (g \circ F^\tau(X_t))(s_t).
\end{equation}
In practice, we take the finite-dimensional projection of \(\mathcal{K}^\tau(X_t)\), a \(dm\times dm\) context-dependent matrix \(K^\tau(X_t)\), to express the evolution as \(X_{t+\tau}\simeq K^\tau(X_t)X_t\) (Methods), which is exact when \(dm\) is sufficiently high depending on the number of eigenmodes \cite{Mezic2005}, and needs to be fulfilled only within the context. 
This can be achieved by taking more observations \(d\) or delay coordinates \(m\) to existing observations.
Intuitively, as \(dm\) increases, the observations provide a progressively richer set of nonlinear features to linearise the dynamics.

Context-wise linearisation achieves two things. 
First, it relaxes the usual requirement of Koopman theory that a single linear operator describe the attractor globally.
Because \(\mathcal{K}^\tau(X_t)\) changes from one context to the next, it overcomes the limitation of finite-dimensional approximations such as DMD to model systems with multiple fixed points or chaotic dynamics (Fig.~\ref{figure_4} and Supp. Fig. \ref{supp_figure_4}). 
Second, as a consequence of Eq. \ref{eq:Koopman}, over the part of the attractor covered by one context, the dynamics is approximately linear (Fig.~\ref{figure_1}b). 
Thus, after centring and whitening the features we may  express the equivariance requirement in Eq. \ref{eq:observationequivariance} as an orthogonal relationship between matrices. 
Namely, transforming the input \(Y_t = Q_tX_t\) by an orthogonal matrix \(Q_t\) should lead to a corresponding change in the output
\begin{equation}\label{eq:observationequivariance_finite}
    K^\tau(Y_t)Y_t = Q_{t+\tau}K^\tau(X_t)X_t.
\end{equation}
If \(Q_t\) varies negligibly over one forecast step, \(Q_{t+\tau}\simeq Q_t\), Eq.~\ref{eq:observationequivariance_finite} reduces to \(O(d)\)-equivariance.

A model satisfying Eq.~\ref{eq:observationequivariance_finite} never needs to know $Q_t$.
Its forecast is a weighted sum of the samples in its context, with weights depending only on inner products between them \cite{Villar2021scalars}, which $Q_t$ leaves unchanged (Supplementary Note~\ref{sec:equivariant_structure}).
Each observer thus applies the same weights to their own samples, obtaining the forecast in their own coordinates.

\subsection*{An observation-equivariant transformer network}

We next construct a neural network that satisfies the observation symmetry exactly, independently of its parameters. 
DMDFormer consists of an encoder, a propagator and a decoder (Fig.~\ref{figure_1}c) as in networks that advance a learnt latent state linearly in time \cite{Lusch2018, Takeishi2017}. 
What distinguishes DMDFormer is its context-wise \(O(d)\)-equivariance (Eq. \ref{eq:observationequivariance_finite}) so that the network adapts upon changing observables.

The encoder maps a context to an internal representation with $D$ features and $L$ time points,
\(
Z_t = \Phi_\theta(X_t)
\in
\mathbb{R}^{D\times L}
\)
and is implemented either as an equivariant multilayer perceptron \cite{Finzi2021} or, more scalably for large datasets, from the inner products between samples (Methods).
The propagator then advances $Z_t$ as a composition of two context-dependent linear maps, one acting on its features and one on its time points (Fig.~\ref{figure_1}d),
\begin{equation}\label{eq:operator_equivariance}
    Z_{t+\tau}=K_S(K_F(Z_t)),
\end{equation}
where \(K_{F,S}=\exp(\tau A_{F,S})\), such that a fitted model can predict at any future time by changing \(\tau\).
We parametrise the generators \(A_F\) and \(A_S\) by self-attentions, the central operation of transformers \cite{vaswani2017}
\begin{equation}\label{eq:attention_matrices}
    A_F(Z_t)=\frac{
q_F k_F^\top
}{
\sqrt{D} 
}v_F,
    \qquad
    A_S(Z_t) = v_S\operatorname{Softmax}
\left(
\frac{
q_S^\top k_S
}{
\sqrt{d_l}
}
\right),
\end{equation}
where $q_{*},k_{*},v_{*}$ are \(D\times d_l\) matrices obtained by learnt linear projections of \(Z_t\) along the sequence axis (Methods). 
This is unlike classical transformers \cite{vaswani2017}, where the projection is along the feature axis.
Finally, the decoder $\Psi_\theta$ then returns the advanced context to the coordinates of the observable.
The network is trained to reconstruct its context and forecast future samples (Methods).
Note that no positional encoding, bias or elementwise nonlinearity is applied to the features, because each would favour particular coordinate directions and break the observation symmetry. 
Yet, on standard forecasting benchmarks this does not come at the cost of expressivity, where DMDFormer performed on a par with a recent Koopman forecaster \cite{Liu2023Koopa} and with pretrained foundation models \cite{Das2024timesfm,Ansari2025chronos2} (Supp.~Fig.~\ref{supp_figure_1}).

The self-attentions \(A_F,A_S\) mirror the properties of DMD operators, conditioned on a context.
The feature attention score, \(q_F k_F^\top\), is a covariance computed over samples of the context, and therefore rotates with the coordinates, $Q\,q_F (Qk_F)^\top=Q\,q_F k_F^\top\,Q^\top$.
Meanwhile, the sequence-attention score $q_S^\top k_S$ acts as a dual and is built from inner products between time points, as in standard transformers, and is thus preserved under orthogonal maps, $(Qq_S^\top) Qk_S=q_S^\top k_S$ as \(Q^\top Q=I\), the identity matrix (Methods and Supplementary Note~\ref{sec:EDMD relation}).
DMD obtains one operator by least-squares regression over the entire dataset, whereas \(A_F\) is a covariance
of the current context weighted by projections learnt over the training attractor and not
a regression on the context (Supplementary Note \ref{sec:EDMD relation}).
This correspondence suggests two testable predictions. 
First, although $A_F(Z_t)$ varies across contexts, globally over the attractor it should recover the DMD operator.
Second, under a change of observables, $A_F$ should transform by conjugation while $A_S$ should remain invariant.

\subsection*{DMDFormer and DMD agree on a limit cycle with shared features}

\begin{figure}[tb!]
    \centering
    \includegraphics[width=\textwidth]{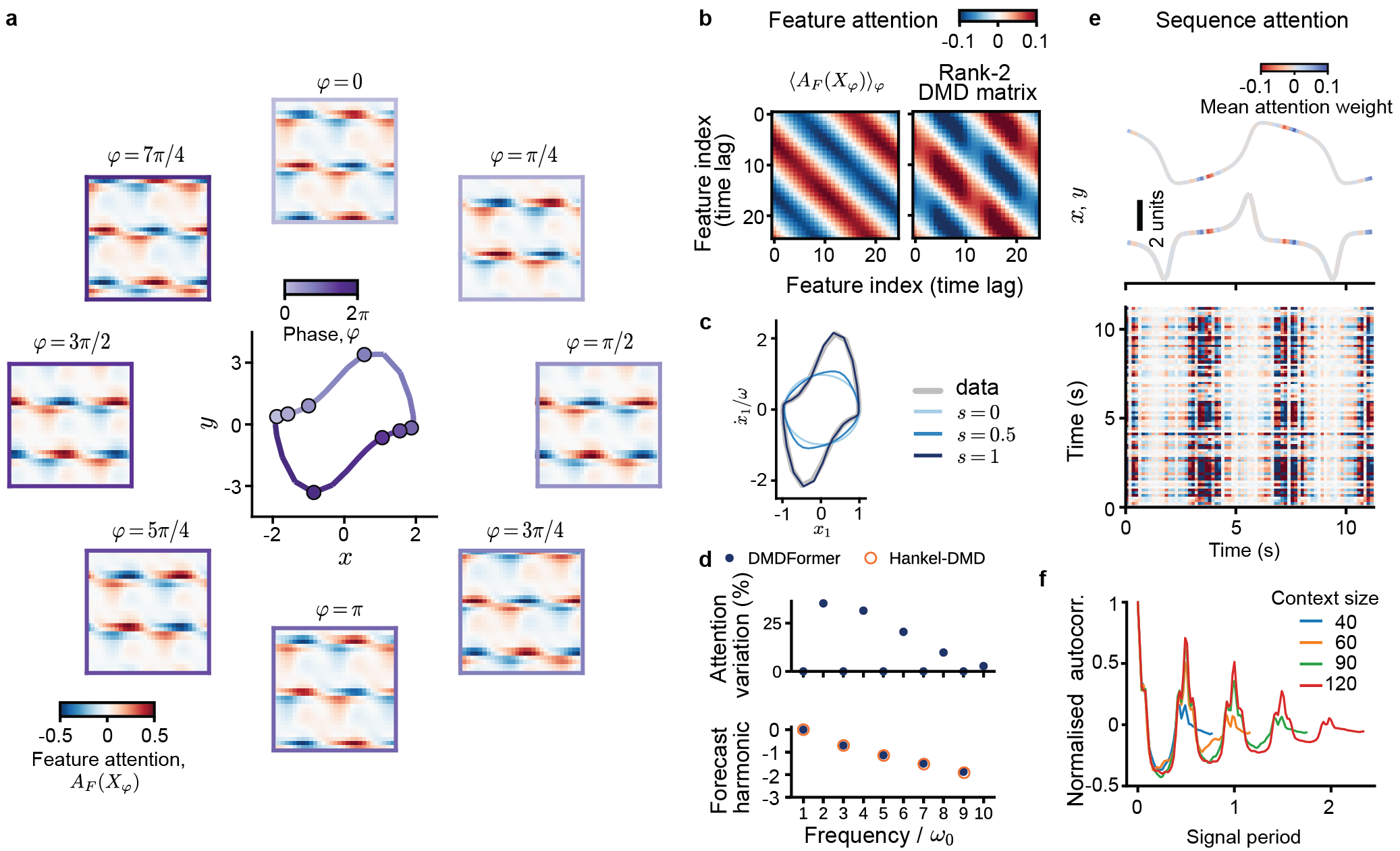}
    \caption{\textbf{Observation-equivariant attention operators on a limit cycle.}
    \textbf{a} Centre: limit cycle of the van der Pol oscillator, coloured by phase. Points mark eight equally-spaced contexts in time. Surround: feature attention matrices \(A_F\) evaluated at contexts show a two-dimensional periodicity. 
    \textbf{b} The feature-attention matrix averaged over the limit cycle is skew-symmetric, closely matching the leading pair of Hankel-DMD modes ($\rho = 0.98$).
    \textbf{c} Interpolation between the predictions of context-dependent feature attention ($s=1$) and phase averaged feature attention ($s=0$). Phase averaged attentions predict the fundamental (sinusoidal) oscillation mode and context predicts the harmonics.
    \textbf{d} Top: Across contexts, the feature attention only varies in even harmonics. Coupled to the fundamental mode, even harmonics drive the odd harmonics of the prediction, which match those of Hankel-DMD.
    \textbf{e} The sequence-attention matrix \(A_S\) is periodic in time (bottom) and nearly identical for the training and the unseen observable (top).
    \textbf{f} Autocorrelation of the sequence-attention weights against time lag, in units of oscillation period, for networks with different context lengths: the weights repeat every half period, whatever the context length.
    }
    \label{figure_2}
\end{figure}

We first tested these predictions on the van der Pol oscillator ($\mu=2$), whose trajectories converge to a stable limit cycle (Fig.~\ref{figure_2}a).
We represented its first coordinate in delay coordinates (\(k=1,d=30\)) and trained networks without an encoder and decoder, so that the attention matrices can be directly compared to Hankel-DMD, a variant of extended DMD acting on delay coordinates as observables (Methods).

With all parameters fixed, the network accurately forecasts an unseen observable, $y_t$, in the same delay coordinates (Supp.~Fig.~\ref{supp_figure_2}a).
As a reference, we compared to Hankel-DMD \cite{Arbabi2017} that fits one fixed operator, $K^{\mathsf{DMD}}$, to all pairs of consecutive delay vectors, valid for all contexts.
We expected that this comparison would reveal how DMDFormer transfers across coordinates. 
Unlike Hankel-DMD, the feature-attention matrix $A_F(X_\varphi)$ varied periodically in both matrix dimensions along the limit cycle, where \(\varphi\) is the phase (Fig.~\ref{figure_2}a). 
As predicted by construction (Eq. \ref{eq:attention_matrices}), the matrices at the same phase for the two observables and at different phases for the same observable differed only by an orthogonal map (Supp.~Fig.~\ref{supp_figure_3}).

To further compare the two models, we projected $A_F(X_\varphi)$ onto the DMD modes to obtain $\widehat A_F(X_\varphi)$ (see Methods).
Averaging all contexts over the limit cycle, $\langle \widehat A_F(X_\varphi)\rangle_\varphi$, produces a rank-two matrix, which agrees with the fundamental pair of modes of $K^{\mathsf{DMD}}$  ($\rho=0.98$; Fig.~\ref{figure_2}b).
Harmonics that give the oscillation its non-sinusoidal shape were generated by the context-dependence of the operator, as shown by interpolating between $\widehat A_F(X_\varphi)$ and $\langle\widehat A_F(X_\varphi)\rangle_\varphi$ (Fig. \ref{figure_2}c).
Moreover, the variation of the attention, $\widehat A_F(X_\varphi) - \langle\widehat A_F(X_\varphi)\rangle_\varphi$, had power only at even multiples of the cycle frequency $\omega_0$, as expected because the van der Pol oscillator is symmetric under $x \mapsto -x$, so that the attention repeats every half cycle (Fig. \ref{figure_2}d, top).
The forecast of DMDFormer in turn contained the odd harmonics, with the same amplitudes relative to the fundamental as the modes of Hankel-DMD (Fig. \ref{figure_2}d).
A context-dependent operator thus generates from a single pair of modes a waveform for which a fixed operator needs one pair per harmonic.

Unlike feature-attention, the sequence-attention \(A_S\) remained nearly invariant across training and unseen views (Fig.~\ref{figure_2}e, top) and across time (Fig.~\ref{figure_2}e, bottom), as expected, repeating every half period (Fig.~\ref{figure_2}e,f) due to the cycle's antisymmetry under a half-period shift. 
We quantified this periodicity using the autocorrelation of the attention weights while varying the temporal context length.
Across the tested context lengths, the dominant attention period remained close to one-half of the signal period, matching the spectral dynamics of the feature attention (Fig.~\ref{figure_2}f).

Together, these results numerically verify the adjoint properties of the two attention operators, as in DMD operators.
Unlike DMD, where adjointness is enforced by construction, in DMDFormer this property is local to the context and emerges during training. 
This mechanism enables transferring the learnt limit-cycle dynamics to an unseen view using the same set of fixed parameters.

\subsection*{Reparametrisation of dynamics under a change of observable}

\begin{figure}[tb]
    \centering
    \includegraphics[width=\textwidth]{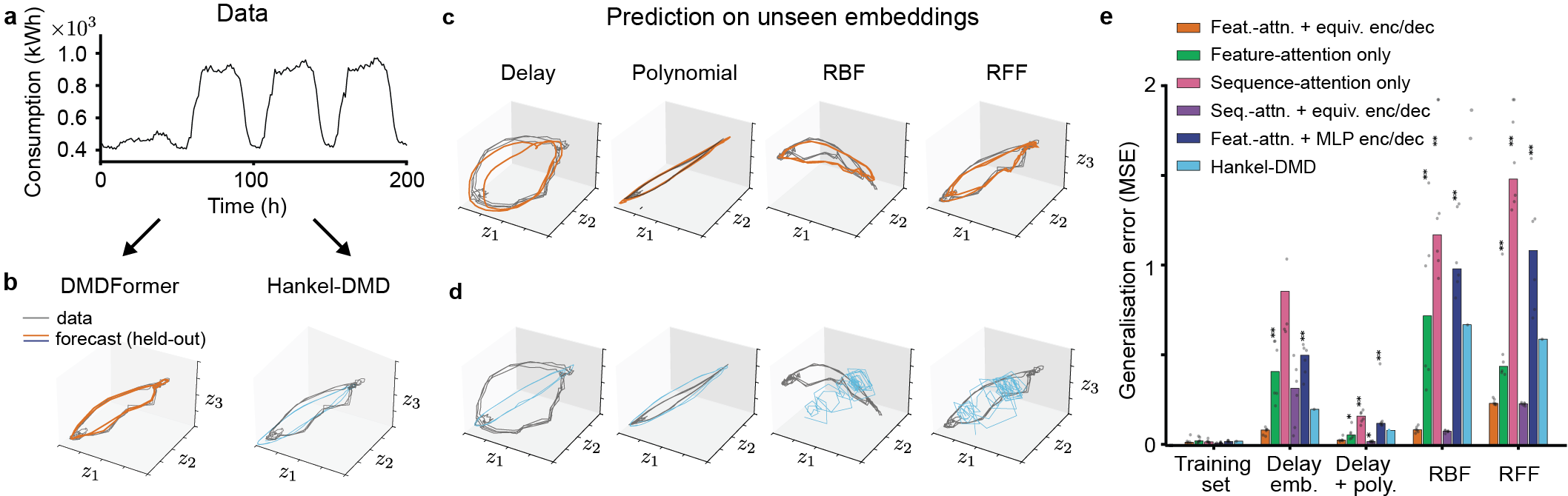}
    \caption{\textbf{Forecasting a time series in features not seen in training.}
    \textbf{a} Time-series of average electricity load from a public data set \cite{trindade2015electricity}.
    \textbf{b} The attractor reconstructed in delay coordinates (\(m=4,k=4\), first three shown) with rollout forecasts by DMDFormer (left) and by Hankel-DMD, a single linear operator fitted in delay coordinates (right). 
    \textbf{c} Rollout forecasts by DMDFormer, with all parameters fixed, in four representations of the series that were not used in training: delay coordinates (\(m=4,k=1\)), second-order polynomial features, radial basis functions (RBF, $w=0.1$) and random Fourier features (RFF, $\gamma=1$).
    \textbf{d} As \textbf{c}, for Hankel-DMD.
    \textbf{e} Forecast error (mean squared error over 100 samples) on the training representation and on four unseen representations. Bars show the median over six independently trained networks (dots). Hankel-DMD is deterministic. Asterisks mark differences from DMDFormer (two-sided Mann--Whitney $U$ test, $n=6$; *: \(p<0.05\), **: \(p<0.01\)).
    }
    \label{figure_3}
\end{figure}

Next we illustrate how a model trained on a single observable of one system can transfer the dynamics it has learnt to new feature representation of the same system, without further training. 
We expected that a linear operator fitted by extended DMD generally cannot adapt to changes in observables because it is tied to the dictionary it was estimated in, which may not be valid for a new observable.

We tested this on a standard forecasting benchmark, a single noisy time series of average electricity load \cite{trindade2015electricity} (Fig.~\ref{figure_3}a).
The signal is near-periodic tracing a ring in delay coordinates (\(m=4,k=4\); Fig.~\ref{figure_3}b).
On this representation alone, we trained DMDFormer, five ablated networks and, as a linear reference, Hankel-DMD \cite{Arbabi2017,Brunton2017}.
Of the ablated networks, three are variants of DMDFormer with sequence attention only or with the encoder-decoder removed, which keep the symmetry, while two break the symmetry by replacing parts of the encoder and decoder with standard multilayer perceptrons (MLPs, Methods).
All models forecast the training representation accurately (Fig.~\ref{figure_3}b and Supp.~Fig.~\ref{supp_figure_5}), although Hankel-DMD needed 24 delays rather than 4, as expected for a single linear operator that must describe the whole attractor rather than one context at a time.

With all parameters fixed, we then evaluated the models on four families of held-out representations: delay coordinates at different lags, second-order polynomial features, radial basis functions and random Fourier features.
None is a rotation of the training representation, so the experiment tests the symmetry outside its exact domain.

The forecasts of DMDFormer and of its sequence-attention version followed the geometry of the attractor in each new representation (Fig.~\ref{figure_3}c).
Hankel-DMD and the other non-equivariant ablated networks instead tended to reproduce the shape of the training attractor (Fig.~\ref{figure_3}d and Supp.~Fig.~\ref{supp_figure_5}).
The forecast errors of these networks were 1.8 to 15 times those of DMDFormer (Fig.~\ref{figure_3}e).
Removing the equivariant encoder also impaired generalisation, demonstrating that delay embedding alone did not produce generalisable features.
Making the MLPs wider or deeper did not close the gap over a 200-fold range of parameter counts (Supp.~Fig.~\ref{supp_figure_6}), so the generalisation gap between models could not be explained by model size alone.

We found a similar dependence on observation symmetry for generalisation for a non-periodic system, the damped Duffing oscillator (Supp. Fig. \ref{supp_figure_4}).
Therefore, transfer of the propagator to new observables depends primarily on the observation symmetry of the network and significantly less on architecture and parametrisation.

\subsection*{Forecasting chaotic systems in unseen coordinates}

\begin{figure}[tbh!]
    \centering
    \includegraphics[width=\textwidth]{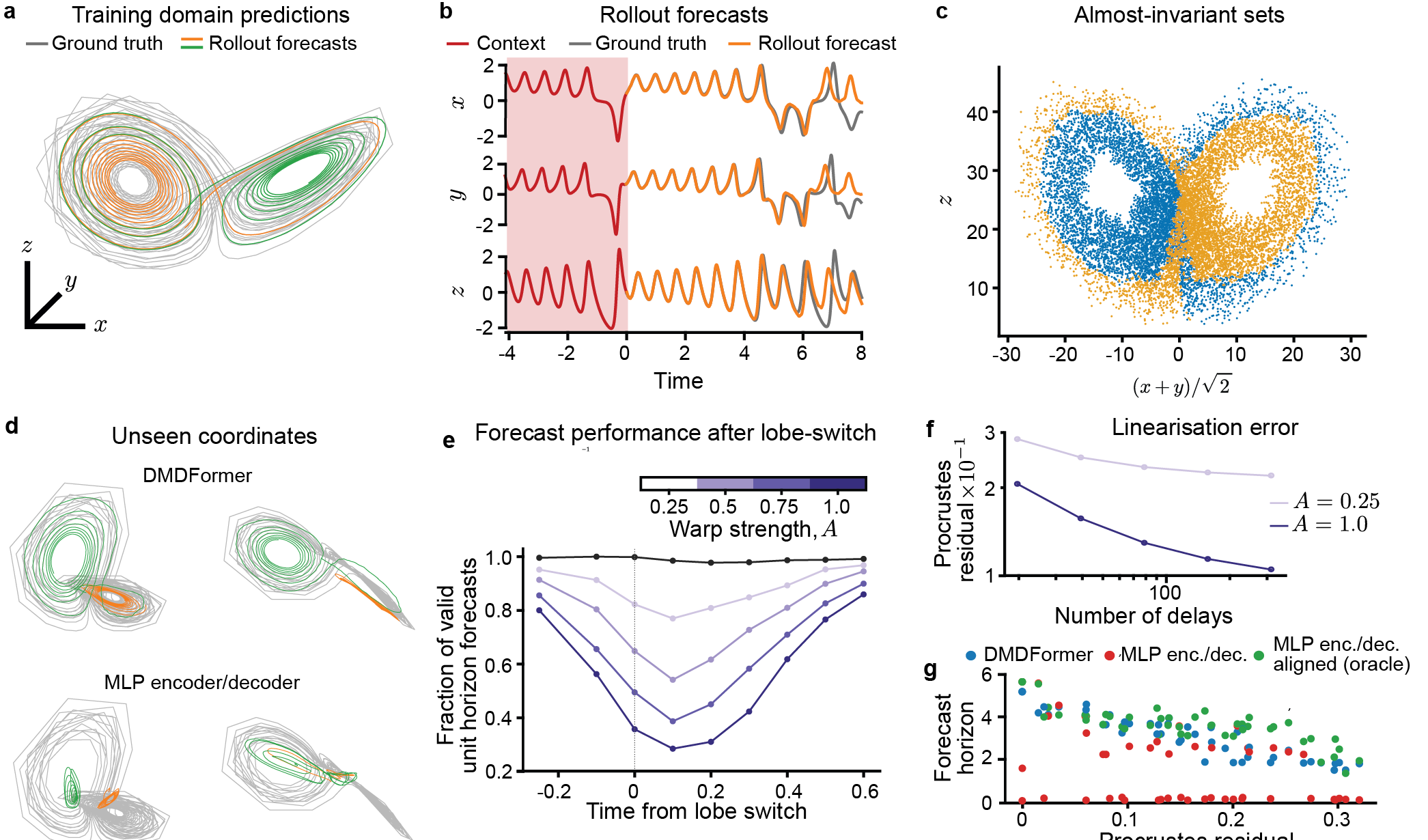}
    \caption{\textbf{Forecasting the chaotic Lorenz system in distorted coordinates.}
    \textbf{a} Rollout forecasts (colours) from two contexts on opposite lobes of the Lorenz attractor (grey denotes training data), in the training coordinates.
    \textbf{b} The three coordinates of one such forecast against time (in time units of the system). Red, context; grey, ground truth; orange, forecast. The forecast tracks the true trajectory beyond the switch between lobes.
    \textbf{c} Almost-invariant sets of the Lorenz attractor recovered from the feature-attention matrices. Points are states along a trajectory, coloured by assigned partition (correlation with the partition computed from the system's states, $\rho=0.92$).
    \textbf{d} Forecasts with all parameters fixed, in two rotated and nonlinearly distorted coordinate systems (left and right), by DMDFormer (top) and by the comparison network with an MLP encoder and decoder (bottom). Colours as in \textbf{a}.
    \textbf{e} Fraction of forecasts across lobe switches which remain bounded after one time unit against their starting point, which is calculated relative to the lobe switch. 
    Forecast performance recovers if sufficient context is provided from the new lobe.
    \textbf{f} Alignment error between the delay coordinates of the original and two distorted observables, against the number of delays. More delays make the two attractors easier to align.
    \textbf{g} Forecast horizon against alignment error for distorted observables. The horizon of DMDFormer shortens gradually as the alignment error grows and is never shorter than that of the comparison network. 
    An oracle which uses concurrent timepoints to linearly align the warps recovers the forecast ability of the comparison network.
    }
    \label{figure_4}
\end{figure}

Chaotic trajectories never repeat, so forecasts can rely neither on phase procession nor on repeating a short context. 
Moreover, a single finite-dimensional matrix cannot reproduce their dynamics unless combined with external forcing \cite{Brunton2017} or using an auxiliary network to parametrise the continuously varying frequencies associated with chaotic systems \cite{Lusch2018}. 
We reasoned that conditioning on context would provide additional expressivity to forecast chaotic systems, whilst remaining interpretable and transferable to unseen observables.

We trained DMDFormer on a single trajectory of either the R\"ossler \cite{Rossler1976} or the Lorenz \cite{Lorenz1963} system, in delay coordinates (\(m=8,k=10\)).
DMDFormer accurately forecast held-out trajectories for several periods, including lobe transitions (Figs. \ref{figure_1}a,b and \ref{figure_4}a).
These forecasts are not repetitions of the context as the context spans about one orbit of the Rössler
attractor, which does not include a burst, yet the rollout produces several
bursts of different heights at the correct times (Fig. \ref{figure_1}a). 
While the rollout errors eventually diverged, as expected from chaotic systems, the trajectories remained confined to the attractors, indicating that DMDFormer operators learn the global organisation of the chaotic attractor.

To further demonstrate this, we considered the almost-invariant sets, two regions of the Lorenz attractor in which trajectories persist for long times and that do not coincide with its two lobes \cite{froyland2009}.
They are typically inferred using Ulam's method, from the second eigenvector of a Markov transition matrix between boxes that partition the state space, which approximates the Perron–Frobenius operator governing the evolution of coarse-grained states.
We instead applied Ulam's method to the context-dependent feature-attentions \(A_F(X_t)\), one corresponding to each state of the system (except the first \(\ell-1\)), treating each as a point in a \(D^2\)-dimensional space (Methods).
We found that the two groups of matrices between which the trajectory switched most rarely closely matched the almost-invariant sets computed directly from the states of the system ($\rho=0.92$; Fig.~\ref{figure_4}c and Supp.~Fig.~\ref{supp_figure_7}a).
Neither the delay coordinates themselves nor the operators of an untrained network recovered this partition (Supp.~Fig.~\ref{supp_figure_7}b,c), showing that the recovery of almost-invariant sets depended on the learnt dynamics.

We then tested transfer to new coordinates, each obtained from the three state variables by a rotation, a linear map, or a random rotation followed by a smooth nonlinear distortion of adjustable strength (\(A\), Methods).
With all parameters fixed, DMDFormer forecasts the R\"ossler system in the unseen warped coordinates across the whole attractor (Fig.~\ref{figure_1}a,b).
For the Lorenz system, its forecasts stayed accurate within the lobe in which they started, significantly outperforming a comparison network with a non-equivariant MLP encoder and decoder. 
As expected, for contexts containing only one lobe, the forecasts left the attractor after lobe switch (Fig.~\ref{figure_4}d) because the context does not causally reveal the orientation of the new lobe.
Yet, forecasts recovered by including sufficient context from the new lobe depending on the warp strength, measured by the fraction of non-diverging trajectories after one time unit (Fig.~\ref{figure_4}e). 

Next we examined the dependence of zero-shot performance on context length. DMDFormer distributionally followed the warped attractor comparably to three pretrained foundation models that were fine-tuned on the unwarped attractor (Supp. Fig. \ref{supp_figure_8}a), albeit outperformed by DynaBase at high context lengths ($>$600 samples or approx. six orbits around the attractor).
Yet, DMDFormer significantly outperformed all models in the degree to which they followed the waveform (power spectrum, Supp. Fig. \ref{supp_figure_8}b) and short-term forecast accuracy (Supp. Fig. \ref{supp_figure_8}c).

Our theory predicts that generalisation should degrade as the context-wise relationship between attractors departs from linearity within a context.
We measured this by the error of the best alignment between the delay coordinates of the original and the distorted observable, which was computed post-training. 
As predicted by linear operator theory, for a given distortion, more delays reduced this error (Fig.~\ref{figure_4}f).
For a given delay dimension, stronger warps increased the alignment error and shortened the forecast horizon (Fig.~\ref{figure_4}g).
Yet, DMDFormer consistently upper-bounded the performance of a benchmark with an MLP encoder and decoder.
Moreover, the warped attractors on which the two models agreed were those for which the warp was weak and did not include a rotational component. 
In fact, using an oracle that used paired data to linearly align the warped system to the original eliminated the discrepancy between DMDFormer and the control (Fig. \ref{figure_4}g).

Taken together, our results show that DMDFormer learns to zero-shot forecast not by copying information from training or inference time, but by learning the global unseen attractor structure and transferring it between observables.

\subsection*{Forecasting neural dynamics in unseen neural populations and animals}

\begin{figure}[tb]
    \centering
    \includegraphics[width=\textwidth]{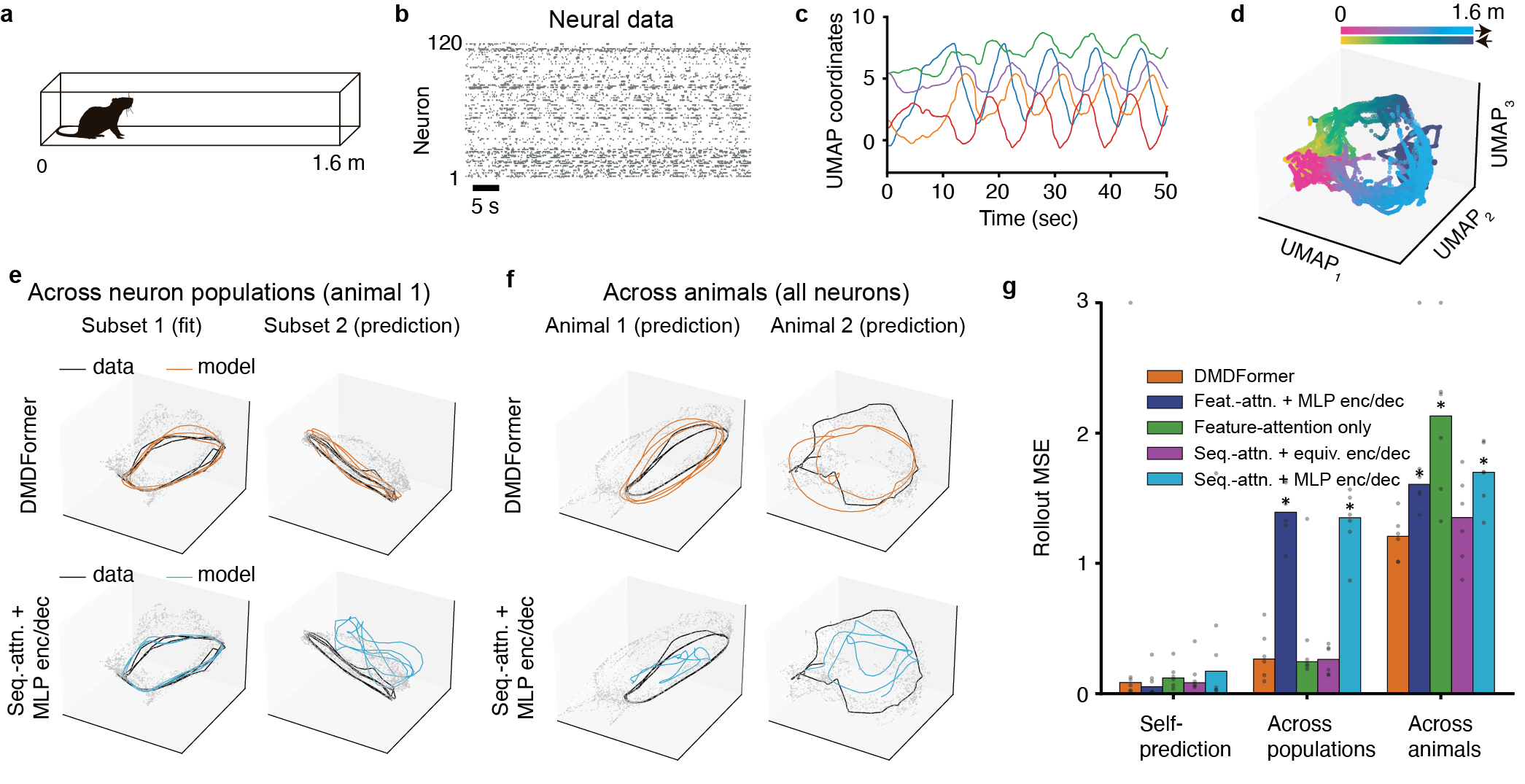}
    \caption{\textbf{Predicting the responses of hippocampal neurons unseen during training}
    \textbf{a} Rat moving alternately in a linear track. 
    \textbf{b} Spike trains of 120 neurons recorded simultaneously in area CA1 of animal 1.
    \textbf{c} Five-dimensional UMAP projection of neural firing rates.
    \textbf{d} The first three UMAP coordinates display a ring manifold in latent space. Colour bars show the animal's position in both running directions.
    \textbf{e} Rollout forecasts over 100 timesteps (12.5~s) of the DMDFormer and the model with an MLP encoder-decoder on the training set of 40 neurons (left) and an independent held-out set of 40 neurons (right). Black dots highlight all recorded neural states, while lines denote the predicted signal.
    \textbf{f} As in \textbf{e}, for the whole population of animal 1 (120 neurons, including the 40 used for training), and for animal 2 (55 neurons) unseen during training.
    \textbf{g} Mean squared error of forecasts, for the training set, for two other groups of neurons of the same animal (across populations) and for two further animals (across animals). 
    Bars, median over six independently trained networks (dots; * denotes \(p<0.05\)).
    }
    \label{figure_5}
\end{figure}

Recordings of neuronal populations are a prime example of partial observation from a large neural circuit. 
Provided the underlying cognitive process is the same, each recording provides different coordinates for the same population dynamics \cite{Gallego2020,Safaie2023}.
We hypothesised that temporal contexts would allow learning a set of invariant weights that can be reparametrised based on contexts from other recorded neurons, even within a different animal.  

We used recordings from area CA1 of the hippocampus of rats running back and forth on a linear track \cite{Grosmark2016,Grosmark2016data} (Fig.~\ref{figure_5}a,b), in which population activity traces a ring that represents the position and running direction of the animal \cite{Schneider2023cebra}.
We used a Gaussian filter with a 5 ms window to convert neural spike trains into a continuous rate variable. 
Then, we divided the 120 neurons of animal 1 at random into three non-overlapping groups of 40 and mapped each group, as well as the neural activity of three other animals (55, 66 and 48 neurons, respectively), into a five-dimensional space with uniform manifold approximation and projection (UMAP) \cite{McInnes2018umap}, a nonlinear method of dimension reduction (Fig.~\ref{figure_5}c,d and Supp. Fig. \ref{supp_figure_9}).
Each UMAP embedding provided an independent feature dictionary and displayed a ring manifold that parametrises the animals' location and running direction in the corridor (Fig. \ref{figure_5}c,d and Supp. Fig. \ref{supp_figure_8}), as expected \cite{Grosmark2016}.
Three animals were retained for further analysis, excluding animal 4, where we could not resolve the ring manifold in UMAP space.

We trained DMDFormer on the embedding of one group of 40 neurons in animal 1, finding that it could zero-shot forecast the dynamics for unseen neural groups (Fig. \ref{figure_5}e, Supp. Fig. \ref{supp_figure_11}). 
DMDFormer also forecasts the dynamics of neurons in held-out animals (Fig. \ref{figure_5}f, Supp. Fig. \ref{supp_figure_12}), which is substantially more challenging, as these animals had different representations of space signified by the different neural manifolds, variability of spatial encoding, and different internal states indicated by the different running speeds and periodicity of neural signals (Supp. Fig. \ref{supp_figure_10}).
Corroborating previous experiments, we found that the zero-shot forecasts depended most significantly on the equivariance of the architecture (Fig. \ref{figure_5}g).
In sum, DMDFormer can generalise to unseen observations of the same ring attractor, even when they were recorded in different experiments and thus contain no matched time points, as long as they represent the same underlying dynamics.

\subsection*{From pupil dynamics to cortex-wide dynamics}

\begin{figure}[tbp]
    \centering
    \includegraphics[width=\textwidth]{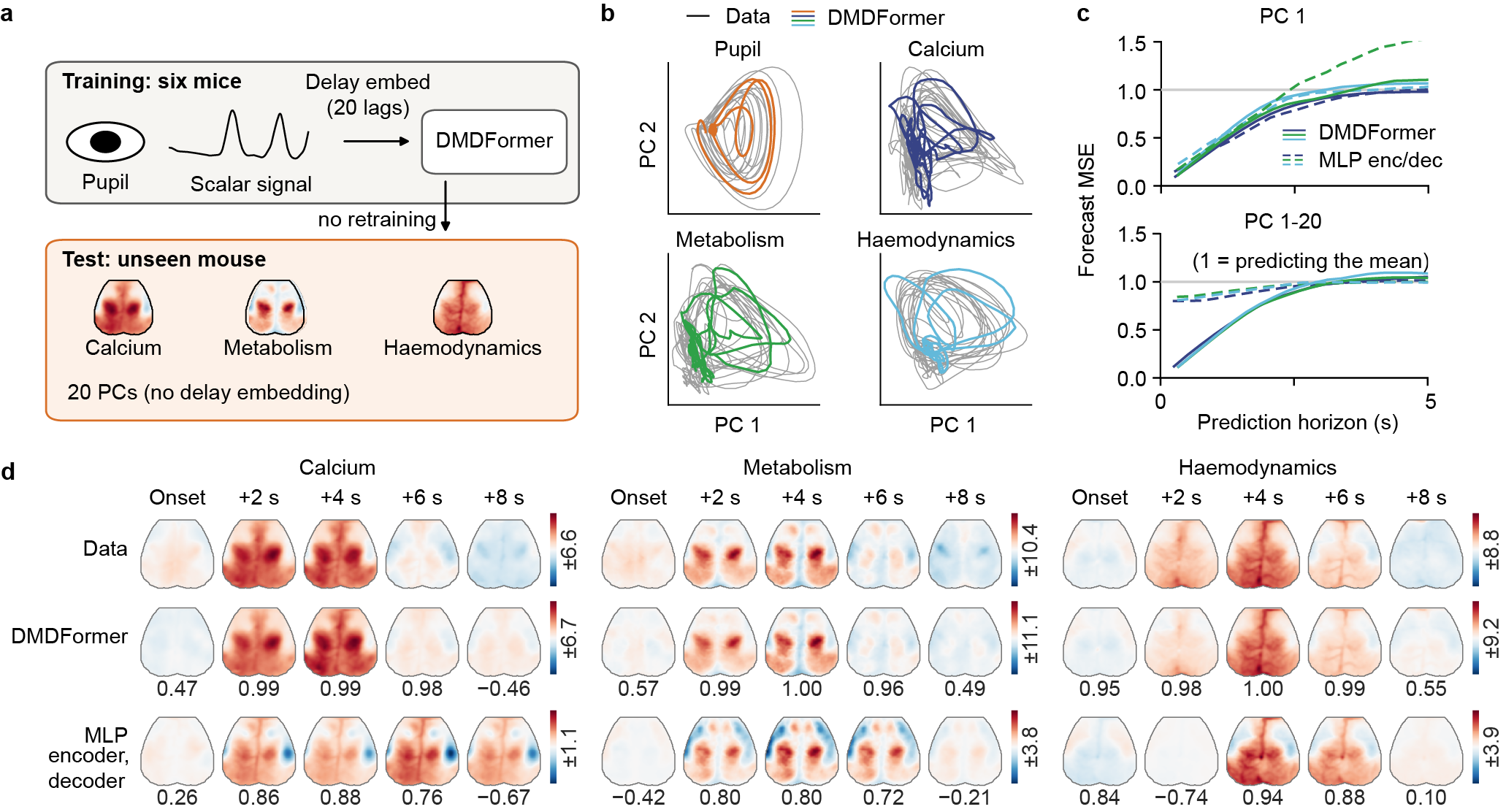}
    \caption{\textbf{A network trained on pupil diameter applied to cortex-wide calcium, metabolic and haemodynamic activity in unseen mice}
    \textbf{a} DMDFormer is trained on the pupil diameter of six mice (20 delay coordinates) and applied without retraining to three widefield imaging modalities of the seventh (calcium; metabolism, flavoprotein autofluorescence; haemodynamics, oxygenated haemoglobin), each represented by its 20 leading principal components.
    \textbf{b} The 20-dimensional attractors of the four modalities visualised in 2 principal coordinates. Grey lines, data; coloured lines, DMDFormer forecasts.
    \textbf{c} Forecast error against prediction horizon in the first principal coordinates (top) and higher principal coordinates (bottom). 
    Lines, median over seven held-out mice, colours as in \textbf{b}. Grey line, predicting the mean. 
    \textbf{d} Cortical activity from the onset of the arousal event in the held-out mouse (top) and forecasts reseeded every 1 s (below). Numbers are spatial correlations with the data.
    }
    \label{figure_6}
\end{figure}

The most demanding change of observable is one in which the biological significance of the coordinates differs.
Changes in arousal state in animals have widespread influence on neural and physiological variables, making it an appropriate system to test generalisation across different modalities.
Recent work by Raut et al. \cite{Raut25} showed that an attractor reconstructed from a time series of pupil diameter indeed accounts for much of the dynamics observed in cortex-wide imaging of neuronal calcium, oxidative metabolism and blood oxygenation, once a mapping from the pupil to each other modality has been fitted to simultaneous recordings.
We asked whether a network that has seen only the pupil can forecast other modalities of cortical activity without paired data.

For each mouse, we delay embedded the scalar pupil dynamics to reconstruct the attractor (\(m=1,k=20\) Fig.~\ref{figure_6}a). 
We observed that arousal events, which we defined to be at least 0.5 standard deviations away from the baseline pupil diameter, occurred stochastically.
We therefore trained DMDFormer with a noise input involving one-sided kicks arriving at random with frequency matching the arousal events, which was sufficient to predict the dynamics around the pupil delay attractor (Fig. \ref{figure_6}b).
In each modality, the arousal events in the leading principal component of the spatial cortical activity are highly correlated with the pupil signal (\(\rho=\)0.84--0.97; Supp. Fig.~\ref{supp_figure_13}a), and predominantly differ in amplitude.
However, the pupil attractor as well as attractors of the first 20 principal components of spatial cortical modalities has distinct geometries, which a linear model cannot account for (Fig. \ref{figure_6}b, \cite{Raut25}).
Yet, with all parameters fixed, the forecasts of DMDFormer followed the attractors of the held-out cortical modalities (Fig.~\ref{figure_6}b).
Importantly, while the first principal component of the spatial activity was forecast by either DMDFormer or a non-equivariant network with an MLP encoder-decoder at comparable accuracy (Fig. \ref{figure_6}c, top, Supp. Fig. \ref{supp_figure_13}b), the nonlinearly related higher principal components were only predictable using DMDFormer (Fig. \ref{figure_6}c, bottom, Supp. Fig. \ref{supp_figure_13}c). Forecasts were possible for a few seconds, corresponding to the average duration of the arousal event (3.4--4.8 s across mice, Fig. \ref{figure_6}c).

Finally, we tested how well DMDFormer predicts the spatial pattern of arousal events, visualised as a heatmap over the cortex (Fig.~\ref{figure_6}d).
For this, we predicted the principal components of cortical activity during isolated arousal states, reseeding predictions every 1s, from which we reconstructed the spatial activity.
We found that DMDFormer predictions outperformed the control network with an MLP encoder-decoder (median spatial \(\rho=\) 0.98 in each modality against 0.74--0.88 of the comparison network).
Our results thus demonstrate that DMDFormer predictions are agnostic to the units of the observable and can forecast dynamics across different experimental modalities which are governed by the same attractor.

\section*{Discussion}

We have introduced observation equivariance, a design principle that allows a learnt evolution law to transfer to nonlinear observations not seen during training.
The central idea is that a description of a dynamical system has a continuous symmetry with respect to a change of observable.
This symmetry is not to be conflated with the symmetry of dynamical flows themselves, of which there may be many or none. 
A dynamical systems model possessing observation equivariance transforms consistently under a smooth change of coordinates in which an evolution law is expressed and, consequently, does not require retraining or fine-tuning to predict a new observation that encodes the same law.
Using this principle, we develop DMDFormer, a transformer architecture that leverages in-context learning during online forecasting to reparametrise the dynamical system in the new observable coordinates.
Through extensive experiments, we show that our framework allows zero-shot generalisation in broad classes of dynamical systems, including fixed points, limit cycles, chaotic systems and noise-driven systems, and in diverse observables, including changes of features, unseen system variables, measurement modalities and entirely different system instances.

The context-dependent linear operators of DMDFormer gain the dynamical expressivity of selective state-space models, which are amongst the most capable time-series forecasting models, in which the context likewise acts as an endogenous parameter \cite{Guo2023}.
In particular, they can predict systems with multiple fixed points or continuous spectra, where linear models classically face a closure problem \cite{Brunton2016}.
Yet, remarkably, they retain a close relationship to linear systems theory and, in turn, interpretability by mirroring the properties of primal and adjoint operators in DMD and Koopman theory \cite{Budisic2012,Williams2015,Guo2023}.
We show that classic dynamical signatures of linear systems theory, including dynamical models and invariant sets, can be readily recovered from the context-dependent operators.
The expressivity and interpretability of our model as a linear system will enable the use of more adaptive transformer architectures in systems and control theory.

Our results bear on how forecasting models generalise and thus have broad relevance to physics and deep learning-based time series modelling.
Classical dynamical systems models are parametrised on one observable and do not generalise to others.
Foundation models generalise through their context, by repeating similar patterns \cite{Zhang2026parroting,Hemmer2026dynabase} or inferring a dynamical operator from a long context spanning the entire attractor \cite{bao2026}.
By contrast, our architecture learns the latent dynamical attractor from an observed time series and then uses a short context to re-express it in the coordinate of the target observable.
DMDFormer thus opens the door towards foundation models that depend less on statistical diversity and long contexts, and more on a faithful geometric representation of the attractor.

Our work also highlights several open problems for forecasting models.
First, a context confined to one state of a multi-state system, e.g., the Lorenz attractor, does not reveal how the change of one observable acts on the other state, so transfer between such regions will require longer contexts, feedback onto the attractor or some target-domain data.
Second, although we assumed that a single latent process dominates each observable, several independent drivers would violate the conjugacy of Eq.~\ref{eq:conjugate_ODE}. 
In future work, resolving different drivers will require supervision through some paired observables, which could provide a powerful method for disentangling shared and distinct causal drivers of observables.

Our framework is agnostic to measurement units and thus addresses data assimilation acquired from multiple measurement modalities and relates complex dynamical patterns across systems driven by the same latent process.
In neuroscience, where aligning dynamics across animals relies on time-aligned trials or behavioural covariates \cite{Safaie2023,Schneider2023cebra}, our results suggest that attractor dynamics, widespread in the brain \cite{khona2022}, can serve as the common reference frame across neural populations, animals and recording modalities.
In the physical sciences, the principle could transfer predictors trained on simulations to sparse experimental observables, or between sensors with different response functions, without refitting.

Coordinate independence has long guided the abstract formulation of physical laws, and symmetries have been hypothesised to matter for machine learning too, above all, for out-of-sample generalisation \cite{Villar2024covariant}.
Our results provide a concrete implementation of this principle and provide a blueprint for building adaptable data-driven dynamical systems.

\section*{Author contributions}

AG conceptualised the study and acquired the funding. RLP and AG performed the mathematical and code development. DG, RLP and AG performed the numerical experiments and wrote the manuscript.

\section*{Acknowledgements}

We thank Iolo Jones, Pierre Vandergheynst and Albert López i Serrano and the Dynamics of Neural Systems Laboratory for inspiring discussions. 
A.G. acknowledges support from an ERC Starting Grant (NEURO-FUSE, Project DOI: 10.3030/101163046) and a WWTF Vienna Research Group grant (VRG24-002).

\section*{Code availability}

The code will be made available upon publication.

\section*{Data availability}

All data sets analysed in this study are public. The electricity load data are available from the UCI Machine Learning Repository (\url{https://doi.org/10.24432/C58C86}).
The benchmark datasets ECL, Traffic and ETTh2 are available from the sources given in refs.~\citen{Lai2018lstnet,Zhou2021informer}.
The hippocampal recordings are available from CRCNS (Collaborative Research in Computational Neuroscience; data set hc-11, \url{https://doi.org/10.6080/K0862DC5}); we used the preprocessed excerpt distributed with ref.~\citen{Schneider2023cebra}.
The pupil and widefield imaging data of ref.~\citen{Raut25} are available from Zenodo (\url{https://zenodo.org/records/17990493}).

\section*{Competing interests}

The authors declare no competing interests.

\section*{Use of artificial intelligence}

The conceptualisation of the project, the formulation of the mathematical framework was done without using AI tools. 
The Python script of the core DMDFormer code, particularly the numerical experiments were partly augmented with Claude Opus 5.5 and Fable 5.2.
We verified each function and used test functions to ensure that the required equivariance property holds up to numerical precision.
We wrote the manuscript by hand and then we used Claude Fable 5.2 to ensure that the formulae accurately corresponded to the code base.

\newpage
\section*{Methods}

\paragraph*{Discrete and continuous context-dependent Koopman operator theory}

Consider a continuous-time dynamical system with state \(s_t\) in a state space \(\mathcal{S}\), observed through \(x_t=g(s_t)\).
We model its evolution over a forecast interval \(\tau\) by a context-dependent flow map \(F^{\tau}(X_t):\mathcal{S}\rightarrow\mathcal{S}\), generated by a vector field \(f(\cdot\,;X_t,\theta)\) in which the context is held fixed,
\begin{equation}\label{eq:flow map}
    s_{t+\tau}
    =
    F^{\tau}(X_t)(s_t)
    =
    s_t+\int_t^{t+\tau}
    f(s_{u};\,X_t,\theta)\,\mathsf{d}u .
\end{equation}
The associated Koopman evolution operator advances a scalar observable
\(\phi:\mathcal{S}\rightarrow\mathbb{R}\) through composition with the flow,
\begin{equation}
    (\mathcal{K}^\tau(X_t)\phi)(s_t)
    =
    \phi\!\left(F^\tau(X_t)(s_t)\right),
\end{equation}
which, applied to each component of \(g\), is the operator of the main text.
Although the flow may be nonlinear, \(\mathcal{K}^\tau(X_t)\) is linear in \(\phi\) (Supplementary Note~\ref{sec:Koopmanexistence}).
For a fixed context, these operators form a one-parameter semigroup in \(\tau\), as in classical Koopman theory, with the context-dependent Koopman generator
\begin{equation}
    \frac{\mathsf{d}}{\mathsf{d}t}\phi(s_t)
    =
    (\mathcal{L}(X_t)\phi)(s_t)
    =
    \nabla\phi(s_t)^\top f(s_t;\,X_t,\theta),
\end{equation}
such that, formally, \(\mathcal{K}^{\tau}(X_t)=\exp\bigl(\tau\,\mathcal{L}(X_t)\bigr)\), which reduces to \(\mathcal{K}^{\tau}=e^{\tau\mathcal{L}}\) for context-independent dynamics.

For computation, the infinite-dimensional observable space is restricted to a finite dictionary
\begin{equation}
    \Phi(x_t)
    =
    \bigl(\phi_1(x_t),\ldots,\phi_D(x_t)\bigr)^\top
    =:
    z_t.
\end{equation}
In this case, the Koopman operator over one sampling interval \(\Delta t\) or its generator can be approximated by finite-dimensional, context-dependent matrices \(K(X_t)\) and \(G(X_t)\),
\begin{equation}
    z_{t+\Delta t}
    \simeq K(X_t)z_t,\quad
    \dot{z}_t\simeq G(X_t) z_t,
    \label{eq:continuous_koopman_finite}
\end{equation}
so that \(z_{t+\tau}\simeq K^\tau(X_t)\,z_t\), with \(K^\tau(X_t)=e^{\tau G(X_t)}\), while the context is held fixed.
With the observable itself as the dictionary, \(K^\tau(X_t)\) is the matrix of Eq.~\ref{eq:observationequivariance_finite}.
DMDFormer parametrises it by the latent context \(Z_t=\Phi_\theta(X_t)\) as \(K_\theta(Z_t)\) (Eq.~\ref{eq:operator_equivariance}), with \(A_F\) in the role of the generator \(G\) in the continuous formulation, and re-evaluates it at every step of a rollout.
The matrices \(K(X_t)\) and \(G(X_t)\) are thus context-dependent finite-dimensional projections whose accuracy depends on the chosen observables and the sampled region of state space.

\paragraph*{The DMDFormer architecture}

DMDFormer comprises an encoder, a context-dependent latent propagator and a decoder.
We write an input context of \(\ell\) observations as
\begin{equation}
    X_t
    =
    \left(x_{t-\ell+1},\ldots,x_t\right)
    \in\mathbb{R}^{d\times\ell}.
\end{equation}
Where the observable is delay-embedded with \(m\) delays and lag \(k\), each sample is replaced by
\begin{equation}
    \widetilde{x}_t
    =
    \left(x_t^\top,x_{t-k}^\top,\ldots,x_{t-(m-1)k}^\top\right)^\top
    \in\mathbb{R}^{dm},
    \label{eq:block_delay_embedding}
\end{equation}
that is, by \(m\) vectors \(u_1,\ldots,u_m\in\mathbb{R}^d\), one per lag.

The encoder maps \(X_t\) to a latent context
\begin{equation}
    Z_t
    =
    \Phi_\theta(X_t)
    \in\mathbb{R}^{D\times L},
\end{equation}
where \(D\) is the number of latent features and \(L\) is the latent sequence length.

DMDFormer applies two encoders in turn, one along the feature and one along the sequence dimension, implemented either as identity (\(D=dm\) or \(L=\ell\)) or as an equivariant encoder. 
For the latter, we used either an equivariant multilayer perceptron (EMLP) \cite{Finzi2021} or a Gram-gated neural network. 
EMLP is more expressive than the Gram-gated network but computationally expensive for large data and high-dimensional inputs.

When the features include delay coordinates, the EMLP implementation treats the \(dm\)-dimensional embedding space as \(d\) copies of the representation of the orthogonal group \(O(m)\), namely, \(\rho(Q) = Q\oplus\cdots\oplus Q = I_{d}\otimes Q \in O(dm)\). 
Without delay embedding, we use \(Q\in O(d)\).
Overall, the encoded context has dimensions
\begin{equation}
    Z_t
    =
    \Phi_\theta(X_t)
    \in\mathbb{R}^{D\times L},
    \qquad
    D=dm.
\end{equation}

For the Gram-gated encoder, we map the feature and sequence dimensions in two steps. For the feature encoding, we reshape Eq. \ref{eq:block_delay_embedding} to be a \(m\times d\) matrix and construct the \(m\times m\) Gram matrix
\begin{equation}
    H_{ij}^\mathsf{feat}(x)
    =
    \frac{u_i^\top u_j}{\sqrt{d}}.
\end{equation}
An MLP maps this to coefficients
\(a_{oi}(H^\mathsf{feat})\) to express the \(o\)-th output vector as linear combinations of \(u_i\)
\begin{equation}
    y_o
    =
    \sum_{i=1}^{m_{\mathsf{in}}}
    a_{oi}(H^\mathsf{feat})\,u_i,
    \qquad
    o=1,\ldots,n_c,
    \label{eq:equivariant_feature_encoder}
\end{equation}
giving a latent space dimension \(D=n_cd\).
For the sequence dimension, the output of the feature encoder is used to form the Gram matrix 
\begin{equation}
    H_t^{\mathsf{seq}}
    =
    \frac{Y_t^\top Y_t}{\sqrt{D}}
    \in\mathbb{R}^{\ell\times\ell}.
\end{equation}
Specifically, it computes
\begin{equation}
    Z_t
    =
    Y_t B
    +
    \alpha\,Y_t A_\theta
    \left(H_t^{\mathsf{seq}}\right),
    \label{eq:gram_sequence_encoder}
\end{equation}
where \(B\in\mathbb{R}^{\ell\times L}\) is learnt, \(A_\theta(H_t^{\mathsf{seq}})\in\mathbb{R}^{\ell\times L}\) is produced by an MLP and \(\alpha\) is a learnt scalar initialised to zero.
Because \(H^{\mathsf{feat}}\) and \(H_t^{\mathsf{seq}}\) are invariant under \(u_i\mapsto Qu_i\) and \(Y_t\mapsto (I_{n_c}\otimes Q)Y_t\), respectively, the encoder is equivariant, \(\Phi_\theta(QX_t)=(I_{n_c}\otimes Q)\,\Phi_\theta(X_t)\) for \(Q\in O(d)\).
Using the identity feature encoder, the network becomes equivariant to all of \(O(D)\).
The latents are scaled by their root-mean-square norm, which preserves equivariance.

The latent propagator consists of \(R\) attention heads.
Within each block, an equivariant normalisation first centres \(Z_t\) along the sequence dimension, divides by the root-mean-square of all entries and multiplies each time point by a learnt gain.
The attention matrices were computed as in Eq.~\ref{eq:attention_matrices}.

In the discrete formulation, the feature- and sequence-attention outputs are concatenated and mapped back to \(L\) temporal coordinates using a bias-free linear projection \(W_o\),
\begin{equation}
    Z_{t+\tau}
    =
    Z_t
    +
    \operatorname{Concat}
    \left[
        U_F,U_S
    \right]W_o,
    \label{eq:dmdformer_block}
\end{equation}
with \(U_F=A_Fv_F\) and \(U_S=v_S\operatorname{Softmax}(A_S)\).
In the continuous formulation, matrix exponentials are applied along the feature and sequence dimensions as in Eq. \ref{eq:attention_matrices}.

Finally, the decoder applies a bias-free linear map from \(L\) to \(\ell\) time points and then an independently parametrised feature map of the form in Eq.~\ref{eq:equivariant_feature_encoder}, or the identity, producing the forecast \(\widehat X_{t+\tau}=\Psi_\theta(Z_{t+\tau})\).

In both formulations, multi-step forecasts (rollouts) were produced autoregressively in observation space: the newest forecast sample is appended to the context, the oldest sample is dropped and the context is encoded again.

\emph{Comparison networks.} In the MLP-encoder networks, the sequence and feature encoder and decoder are multilayer perceptrons (MLPs) applied at each time point and the time map of the encoder is an MLP applied along time to each feature.

\paragraph*{Network training}

We divided the data sequentially into training, validation and test sets using \(80\%\), \(10\%\) and \(10\%\) of the time points, respectively. 
Training used pairs of contexts \((X_t, X_{t+\tau})\), where \(X_{t+\tau}\) starts \(\tau\) samples after \(X_t\).

The encoder and decoder produced a reconstruction of the input context,
\begin{equation}
    \widehat X_t^{\,\mathsf{rec}}
    =
    \Psi_\theta\!\left(\Phi_\theta(X_t)\right).
\end{equation}
In the discrete formulation (van der Pol, Fig.~\ref{figure_2}d,e; forecasting benchmark), one application of the propagator (Eq.~\ref{eq:dmdformer_block}) mapped \(X_t\) to \(X_{t+\tau}\) with \(\tau=\mathcal{T}\).
In the continuous formulation, used in all other experiments, the prediction \(X_{t+\tau}\) was made with \(\tau\) chosen uniformly from \(\{1,\dots,\mathcal{T}\}\) for each training example, corresponding to a physical forecast interval \(\tau\Delta t\).

When delay coordinates were built inside the network (van der Pol; Lorenz, Fig.~\ref{figure_4}c) or the input was a whitened delay vector (Lorenz, R\"ossler, arousal), both loss terms were evaluated only on the \(d\) measured coordinates of each sample, for whitened inputs after undoing the whitening.
The delayed components were not included in the loss because they are deterministic copies of previous measurements rather than independently predicted variables.
Let \(\operatorname{last}(\cdot)\) select the final temporal coordinate of a context.
We used the following loss function
\begin{equation}
    \mathcal{L}
    =
    \mathcal{L}_{\mathsf{pred}}
    +
    \mathcal{L}_{\mathsf{rec}},
    \label{eq:total_training_loss}
\end{equation}
composed of a reconstruction loss term
\begin{equation}
    \mathcal{L}_{\mathsf{rec}}
    =
    \operatorname{MSE}
    \left(
        \widehat X_i^{\,\mathsf{rec}},
        X_i
    \right),
    \label{eq:reconstruction_loss}
\end{equation}
and a forecast loss term
\begin{equation}
    \mathcal{L}_{\mathsf{pred}}
    =
    \frac{1}{h}
    \sum_{j=1}^{h}
    \operatorname{MSE}
    \left[
        \operatorname{last}
        \left(\widehat X_i^{(j)}\right),
        \operatorname{last}
        \left(X_i^{(j)}\right)
    \right].
    \label{eq:prediction_loss}
\end{equation}
Note that as both loss terms are in the observation space, no balancing is necessary. 

Unless stated otherwise in Supplementary Table~\ref{tab:parameters}, which gives the batch size, epochs, input noise and training horizon \(\mathcal{T}\) of each experiment, network parameters were optimised using AdamW with a constant learning rate of \(10^{-3}\) and a weight decay of \(10^{-4}\), and the weights after the last epoch were used. Gradients were clipped to a maximum Euclidean norm of \(1\).
Where Supp. Table~\ref{tab:parameters} lists input noise, Gaussian noise of that standard deviation was added to the input contexts during training.
The Lorenz, R\"ossler and arousal experiments included a second curriculum training stage on the network's own rollouts, in which the number of unrolled steps was progressively increased and the loss was averaged over the unrolled steps.
Gaussian noise was added to the initial context and, afresh at every unrolled step, to the context given to the network (Supplementary Table~\ref{tab:parameters}).

\paragraph*{Case study: comparison with DMD operators on van der Pol oscillator }

The van der Pol oscillator is a two-dimensional system
\begin{equation}
\dot{x}=y,
\qquad
\dot{y}=\mu(1-x^2)y-x.
\label{eq:vanderpol}
\end{equation}
With \(\mu=2\), the long-term dynamics approach a stable limit cycle. 
We simulated one trajectory from an initial condition sampled uniformly from \([-3,3]^2\), integrated with the adaptive-step LSODA solver (\texttt{scipy.integrate.\allowbreak odeint}) and sampled every \(\Delta t=0.15\) for 1,750 time units.
Networks without encoder and decoder were trained on the first \(80\%\) of \(x\) in delay coordinates and analysed on the last \(20\%\) (Supplementary Table~\ref{tab:parameters}).
Hankel-DMD \cite{Arbabi2017} was fitted by least squares to consecutive delay vectors, projected onto their six leading principal directions.
Its eigenvectors are the DMD modes of Fig.~\ref{figure_2}b, and \(\rho\) is the Pearson correlation between the entries of the generator of its lowest-frequency pair of modes and those of \(A_F\) averaged over the same contexts.

\paragraph*{Case study: stability to different feature representations}

We studied how DMDFormer generalises to different feature representations on a noisy, but periodic real-world dataset and a non-periodic synthetic dynamical system.
For the former, we used a scalar electricity-load time-series dataset \cite{trindade2015electricity} representing the average consumption across 321 Portuguese households, sampled at 30-minute intervals, yielding 5000 samples or approx. 104 days of data. We reconstructed the state using a delay embedding, standardised over time (Supplementary Table \ref{tab:parameters}). 
For the last, we used the unforced Duffing oscillator
\begin{equation}
\dot{q}=p,
\qquad
\dot{p}
=
-\delta p-\alpha q-\beta q^3,
\label{eq:duffing}
\end{equation}
where \(\alpha=-1\), \(\beta=1\) and \(\delta=0.12\). 
We set \(\alpha<0\) and \(\beta>0\), such that the system has two stable equilibria at
\((q,p)=(\pm\sqrt{-\alpha/\beta},0)\). 
We simulated 200 trajectories from initial conditions uniform on the annulus \(2\le\|(q,p)\|\le3.8\) with LSODA for 60 time units, sampled every \(\Delta t=0.1\), and trained on delay coordinates of the state.
See Supplementary Table~\ref{tab:parameters} for hyperparameters used for training.

Hankel-DMD \cite{Arbabi2017,Brunton2017} was fitted to the training embedding stacked over 30 lags spaced by 4 samples, with rank 30 selected by rollouts on the last 1000 samples, and refitted on the whole series.

\emph{Different feature embeddings.} After training, all parameters were fixed, and the models were evaluated on four families of five-dimensional feature embeddings: different delay embeddings with \(k\in\{1,\ldots,5\}\) (\(k=1\) reproduces the training embedding); second-order polynomial embeddings of \((x_t,x_{t-\delta})\) (all monomials of degree one and two), with \(\delta\in\{1,\ldots,5\}\); radial-basis embeddings concatenating the standardised \((x_t,x_{t-1})\) with three Gaussian functions \(\exp(-w^2\|\cdot-c_i\|^2)\) with random centres \(c_i\), \(w\in\{0.1,0.2,0.3,0.4,0.5\}\); and random-Fourier embeddings concatenating the standardised \(u=(x_t,x_{t-1},x_{t-2})\) with \((\cos\omega^\top u,\sin\omega^\top u)\), \(\omega\sim\mathcal{N}(0,2\gamma I)\), \(\gamma\in\{0.25,0.5,1,2,4\}\).
The embeddings were standardised coordinate-wise.

\paragraph*{Forecasting benchmark}

For Supplementary Fig.~\ref{supp_figure_3}, DMDFormer was compared with Koopa \cite{Liu2023Koopa} and four pre-trained foundation models \cite{Das2024timesfm,Ansari2025chronos2,ansari2024} on ECL (321 channels), Traffic (862 channels) and ETTh2 (7 channels), split in time 70/10/20\% (ETTh2, 12/4/4 months) and standardised with training statistics.
Every model forecasts the next 48, 96, 144 or 192 samples from at most twice as many preceding samples.
DMDFormer, with the equivariant or with an MLP encoder, was used in the discrete formulation to forecast multiple time steps at once to allow comparison with the other models. 
Each context was normalised per channel by its own mean and standard deviation. 
On ECL, the 321 channels formed the observable, whereas on Traffic and ETTh2 each channel was forecast separately with shared weights from delay coordinates. 
Koopa was trained with its published code, and the foundation models were applied without fine-tuning.
Trained models were run with three random seeds (five for ETTh2).

\paragraph*{Case study: chaotic systems}

We simulated the Lorenz system
\begin{equation}
\dot{x}
=
\sigma(y-x),
\qquad
\dot{y}
=
x(\rho-z)-y,
\qquad
\dot{z}
=
xy-\beta z,
\label{eq:lorenz}
\end{equation}
using the standard parameters
\(\sigma=10\), \(\rho=28\) and \(\beta=8/3\), starting from
\((x_0,y_0,z_0)=(0.1,0.1,0.1)\).
For the Rössler system, the equations were
\begin{equation}
\dot{x}
=
-y-z,
\qquad
\dot{y}
=
x+ay,
\qquad
\dot{z}
=
b+z(x-c),
\label{eq:rossler}
\end{equation}
with parameters \(a=0.15\), \(b=0.2\) and \(c=10\), starting from
\((x_0,y_0,z_0)=(1,1,0)\).

\emph{Data generation} Trajectories were integrated with the adaptive-step LSODA solver and sampled at a fixed interval \(\Delta t\). For the Lorenz system we used \(\Delta t=0.01\) and integrated until \(t=8000\), discarding the initial \(5\) time units (\(500\) samples) as transients. For the Rössler system we used \(\Delta t=0.06\) and integrated until \(t=48000\), discarding the initial \(50\) time units (\(833\) samples) as transients. State coordinates were then standardised to zero mean and unit variance per coordinate over the time domain.

\emph{Training} DMDFormer was trained on delay-coordinate vectors (Supplementary Table~\ref{tab:parameters}) and fine-tuned as the autoregressive horizon was increased to span typical transitions between the two Lorenz lobes. During inference, autoregressive forecasts were initialised from whitened contexts (Eq.~\ref{eq:lorenz_zca}) and performed for 1200 samples (R\"ossler, 400). The R\"ossler network was trained in the same way.

\emph{Computation of almost-invariant sets.} We computed the almost-invariant sets of the Lorenz system in three ways: (1) from the states of the system, (2) from delay embeddings of the state and (3) from the feature-attention operators \(A_F(X_t)\) of the contexts ending at each state.

We followed Ulam's method as described in Froyland and Padberg \cite{froyland2009}, which consists of partitioning the state space into a finite number of cells, estimating the transitions between these cells as a stochastic Markov matrix whose second eigenvector provides the partitions.
To reproduce the results of Froyland and Padberg, we used box-discretisation to partition the attractor with cubes of side \(0.47\) (19{,}368 occupied boxes).
For cases (2-3), because of the higher-dimensional spaces, we used k-means clustering into \(k=400\) cells.
We then integrated \(1000\) uniformly distributed points per cluster over a time of \(\tau=0.2\). 
From these trajectories, we estimated the cluster-to-cluster Markov transition matrix \(P\), restricted it to its largest strongly connected component.
Using its stationary measure \(\mu_\infty\) we symmetrised \(P\) as \(R=\tfrac12\bigl(D^{1/2}PD^{-1/2}+(D^{1/2}PD^{-1/2})^{\top}\bigr)\) with \(D=\mathrm{diag}(\mu_\infty)\). 
We then computed its second eigenvector \(v_2\) (rescaled by \(D^{-1/2}\)) and thresholded it at the level that maximised \(\min\{\rho(A),\rho(A^c)\}\), where \(\rho(A)\) is the probability of remaining in set \(A\) after time \(\tau\).

When applying the box discretisation methods to the state of the system, the eigenvalues and the resulting sets reproduced those of Ref.~\citen{froyland2009} (Supp. Fig. \ref{supp_figure_7}a).
When applied to delay embedding-based estimates, the procedure was the same (Supp. Fig. \ref{supp_figure_7}c).
To apply the method to the context-dependent feature-attentions, we evaluated \(A_F(X_t)\) on contexts (49{,}913 contexts) with the network described in Supplementary Table~\ref{tab:parameters} and normalised each operator to unit Frobenius norm.
The Lorenz system is symmetric under \((x,y,z)\mapsto(-x,-y,z)\), and the almost-invariant sets are exchanged by this symmetry.
We therefore kept only the entries of \(A_F\) that change sign under it and projected them onto their first \(64\) principal components.
To remove the variability caused by reaching a state through different histories, we replaced the operator at each state by the average over the \(15\) nearest states on other passes of the trajectory.

\emph{Whitening.} Delay vectors \(\phi_t\) of observables may not form an orthogonal basis set and hence the relationship between different contexts is in general linear and not orthogonal. We therefore orthonormalised the basis by whitening the delay vectors as
\begin{equation}
\widetilde{\phi}_t
=
(\Sigma+\epsilon\bar\lambda I)^{-1/2}
(\phi_t-\mu),
\label{eq:lorenz_zca}
\end{equation}
with covariance matrix
\(
\Sigma
=
\frac{1}{N}
\sum_{t=1}^{N}
(\phi_t-\mu)(\phi_t-\mu)^\top,
\)
mean \(\mu\), \(\bar\lambda\) the mean eigenvalue of \(\Sigma\) and a regularisation constant \(\epsilon\) (Supplementary Table~\ref{tab:parameters}).

\emph{Warped systems.} We changed the coordinates of the Lorenz system in three different ways through (1) rotations, (2) random linear maps, and (3) nonlinear warps. The latter were obtained by composing a random orthogonal transformation \(\bar{x}_t=Qx_t\) where \(Q\in O(3)\) with a nonlinearity according to
\begin{equation}
y_t
=
\bar{x}_t
+
A\tanh(\bar{x}_t)
+
B\left(
\bar{x}_t^{2}
-
\left\langle
\bar{x}^{2}
\right\rangle_t
\right).
\label{eq:random_lorenz_warp}
\end{equation}
The nonlinearity and square were applied elementwise and
\(\langle\cdot\rangle_t\) denotes the temporal mean. The matrix entries were drawn independently as
\( A_{ij}
\sim
\mathcal{N}\left(0,(0.2s)^2\right),
B_{ij}
\sim
\mathcal{N}\left(0,(0.12s)^2\right),
\)
where \(s\in\{0.25,\dots,3\}\) is the warp strength.
Each transformed trajectory was standardised coordinate-wise after applying the warp.
Because our theory would only hold for warped attractors that maintain topological equivalence, we eliminated all warps that were not topology-preserving.
To this end, we sampled 4000 target points, identified each point’s nearest neighbour in the transformed coordinates (among points at least 50 samples apart in time), and discarded the warp if any of these neighbours lay farther than 1 from the point in the standardised source coordinates.

\emph{Measuring alignment between attractors.} To quantify how closely each target representation satisfied the assumed orthogonal transformation law, we calculated an orthogonal Procrustes residual between the time-aligned source and target delay coordinates
\begin{equation}
r_{\mathrm{orth}}
=
\min_{Q}
\frac{
\|
\widetilde{\Phi}_{x}Q
-
\widetilde{\Phi}_{y}
\|_F
}{
\|
\widetilde{\Phi}_{y}
\|_F
}.
\label{eq:lorenz_procrustes}
\end{equation}
This paired calculation was performed only as a post hoc diagnostic and was not supplied to DMDFormer during forecasting.

\paragraph*{Case study: hippocampal dynamics}

We used the CA1 recordings of Grosmark and Buzsáki \cite{Grosmark2016} from four rats running back and forth along a linear track, with spike trains binned at \(25\) ms.
Spike counts were smoothed with a Gaussian kernel of standard deviation \(5\) bins (\(125\) ms) and square-root transformed to stabilise their variance.
Because the recorded populations differ in size (\(120\), \(55\), \(66\) and \(48\) neurons) whereas the input dimension of the model is fixed by the training data, we projected each population independently into five dimensions with UMAP (\(100\) nearest neighbours, minimum distance \(0.1\), Euclidean metric, fixed random seed).
The animal with \(48\) neurons was excluded because no ring manifold could be resolved in its projection.
To obtain partial observations of the same dynamics within one animal, we drew a single random permutation of the \(120\) neurons of animal 1 and split it into three disjoint populations of \(40\) neurons, each projected separately.
Since every projection was computed independently, the resulting coordinate systems are unrelated across populations and animals.
We discarded the first \(500\) bins (\(12.5\) s) of each session, subsampled the projections by a factor of five to a step of \(125\) ms, and standardised each coordinate to zero mean and unit variance.
Models were trained on the first \(40\)-neuron population of animal 1 only, with contexts of \(100\) steps (\(12.5\) s), a latent context of \(50\) steps and \(45\) latent features, for \(100\) epochs with a two-step forecasting loss (batch size \(64\), learning rate \(10^{-3}\)).

\paragraph*{Case study: pupil and cortex-wide arousal dynamics}

We used the data from ref.~\citen{Raut25}: pupil diameter and widefield imaging of the dorsal cortex (calcium fluorescence, jRGECO1a; flavoprotein autofluorescence, metabolism; oxygenated haemoglobin, haemodynamics) of seven head-fixed mice at 20 Hz (600 s each).
Following ref.~\citen{Raut25}, each imaging modality was reduced to its 20 leading spatial components by singular value decomposition of the whole recording and standardised.

For each mouse, DMDFormer was trained on the pupil of the other six, in whitened delay coordinates (Eq.~\ref{eq:lorenz_zca}, Supplementary Table~\ref{tab:parameters}).
In the comparison network, MLPs with two hidden layers of 64 units map the 20 coordinates to 60 features and back; the time map is kept.

\emph{Noise-driven dynamics.} Without input, rollouts relax to the mean and excursions are triggered by inputs that the pupil does not reveal in advance.
To simulate sustained dynamics, rollouts were driven by random kicks arriving with probability \(p_{\mathrm{k}}\) per step, of uniform size with mean square \(\sigma^2\) per step, spread over 2 s.
The parameters \(p_{\mathrm{k}}\) and \(\sigma\) were the only quantities fitted to the held-out mouse, and were chosen from a grid to match the standard deviation, skewness and excursion rate of its pupil.

\emph{Application to cortex-wide activity.} With all parameters fixed, forecasts were started every second and were compared with the observed ones by spatial correlation.
Arousal events were taken to be upward crossings of 0.5 standard deviations by the first calcium component, at least 10 s apart.

\bibliographystyle{plain}
\bibliography{bibliography}

\newpage
\setcounter{figure}{0}
\renewcommand{\figurename}{Supplementary Figure}
\renewcommand{\thefigure}{\arabic{figure}}
\renewcommand{\theHfigure}{S\arabic{figure}}   

\section*{Supplementary notes}

\refstepcounter{suppnote}

\subsection*{Supplementary Note \thesuppnote:
Existence of context-dependent Koopman operators}
\label{sec:Koopmanexistence}

Koopman theory \cite{Koopman1932} describes a finite-dimensional nonlinear system by a linear operator that advances observables, that is, functions of the state, rather than the state itself.
It always exists, but a matrix representation, which computations require, is exact only for a finite set of observables whose future values are linear combinations of their present values (closure).
No such set contains the state variables for systems with multiple fixed points or continuous spectra \cite{Brunton2016,Brunton2017}, which a single matrix can therefore only approximate.

Letting the operator depend on the context relaxes the closure requirement, because the matrix for each context needs to be accurate only locally.
Here we extend the existence result to such operators: every context \(X_t\) defines a linear operator \(\mathcal{K}^\tau(X_t)\) that satisfies Eq.~\ref{eq:Koopman}.

\emph{Setting and assumptions.}
The system has a hidden state \(s_t\) in a state space \(\mathcal{S}\) and is observed through \(x_t=g(s_t)\in\mathbb{R}^d\).
Given a context \(X_t=(x_{t-\ell+1},\ldots,x_t)\), the state is advanced over a horizon \(\tau\) by the flow map \(F^\tau(X_t):\mathcal{S}\to\mathcal{S}\) of Eq.~\ref{eq:flow map}, which is generated by the vector field \(f(\cdot\,;X_t,\theta)\).
The context acts as a parameter: it selects the vector field and is then held fixed while the state is advanced.
We make three assumptions.
\begin{itemize}
    \item[(i)] \emph{Bounded dynamics.}
    \(\mathcal{S}\) is a compact (closed and bounded) subset of a Euclidean space, for example a closed, bounded region around the attractor.
    For every context, trajectories that start in \(\mathcal{S}\) remain in \(\mathcal{S}\) (forward invariance).
    \item[(ii)] \emph{Regular dynamics.}
    For every context, \(f(\cdot\,;X_t,\theta)\) is locally Lipschitz on a neighbourhood of \(\mathcal{S}\), as is any continuously differentiable vector field.
    \item[(iii)] \emph{Continuous measurement.}
    The function \(g:\mathcal{S}\to\mathbb{R}^d\) is continuous.
\end{itemize}

\emph{Step 1: the flow map is well defined.}
Fix a context \(X_t\).
By assumption (ii), each state in \(\mathcal{S}\) has a unique trajectory, which depends continuously on its initial state.
By assumption (i), this trajectory stays in the bounded set \(\mathcal{S}\) and is therefore defined for every horizon \(\tau\geq0\).
Hence \(F^\tau(X_t)\) is a continuous map from \(\mathcal{S}\) to itself.
Only this property is used below, so the result also holds in discrete time if each update is such a map.

\emph{Step 2: the operator is linear and bounded.}
A scalar observable is a continuous function \(\phi:\mathcal{S}\to\mathbb{R}\); each component of \(g\) is an example.
Let \(C(\mathcal{S})\) be the space of scalar observables, with size measured by the largest absolute value, \(\|\phi\|_\infty=\max_{s\in\mathcal{S}}|\phi(s)|\).
As in the Methods, for each context we define
\begin{equation}\label{eq:Koopman_definition}
    (\mathcal{K}^\tau(X_t)\phi)(s)
    =
    \phi\bigl(F^\tau(X_t)(s)\bigr),
    \qquad
    s\in\mathcal{S}.
\end{equation}
In words, \(\mathcal{K}^\tau(X_t)\phi\) is a new observable: for a system in state \(s\), it returns the value that \(\phi\) will take a time \(\tau\) later.
It is continuous, being the composition of two continuous maps, so \(\mathcal{K}^\tau(X_t)\) maps \(C(\mathcal{S})\) to itself.

The operator is linear, however nonlinear the flow map: for any \(\phi_1,\phi_2\in C(\mathcal{S})\) and \(a,b\in\mathbb{R}\),
\begin{equation}
\begin{aligned}
    \bigl(\mathcal{K}^\tau(X_t)(a\phi_1+b\phi_2)\bigr)(s)
    &=
    a\,\phi_1\bigl(F^\tau(X_t)(s)\bigr)
    +
    b\,\phi_2\bigl(F^\tau(X_t)(s)\bigr)\\
    &=
    a\,\bigl(\mathcal{K}^\tau(X_t)\phi_1\bigr)(s)
    +
    b\,\bigl(\mathcal{K}^\tau(X_t)\phi_2\bigr)(s).
\end{aligned}
\end{equation}

The operator is also bounded: since \(F^\tau(X_t)(s)\) lies in \(\mathcal{S}\), every value of \(\mathcal{K}^\tau(X_t)\phi\) is a value that \(\phi\) takes somewhere in \(\mathcal{S}\), and therefore
\begin{equation}
    \|\mathcal{K}^\tau(X_t)\phi\|_\infty
    =
    \max_{s\in\mathcal{S}}\bigl|\phi\bigl(F^\tau(X_t)(s)\bigr)\bigr|
    \leq
    \max_{s\in\mathcal{S}}|\phi(s)|
    =
    \|\phi\|_\infty.
\end{equation}
Thus, for every context, \(\mathcal{K}^\tau(X_t)\) is a bounded linear operator on the infinite-dimensional space \(C(\mathcal{S})\).

\emph{Step 3: application to the observable \(x_t\).}
By assumption (iii), each of the \(d\) components of \(g\) belongs to \(C(\mathcal{S})\).
Applying \(\mathcal{K}^\tau(X_t)\) to each component and evaluating the result at the current state \(s_t\) gives
\begin{equation}
    (\mathcal{K}^\tau(X_t)\,g)(s_t)
    =
    g\bigl(F^\tau(X_t)(s_t)\bigr)
    =
    g(s_{t+\tau})
    =
    x_{t+\tau}.
\end{equation}
The first equality is Eq.~\ref{eq:Koopman} and the second follows from Eq.~\ref{eq:flow map}.
The operator thus turns \(g\), which returns the present observable \(x_t\), into the function that returns the future observable \(x_{t+\tau}\).

\emph{Role of the context.}
For one context, Steps 1--3 are the classical Koopman construction.
Repeating them for every context gives a family of operators, as for dynamical systems that depend on a parameter \cite{Guo2023}.
Here, the parameter is not exogenous but rather the recent history \(X_t\) of the observable itself.
Linearity therefore refers to the observable \(\phi\), with the context held fixed: the operator may depend on the context nonlinearly, so the forecast remains a nonlinear function of the context.
After every step of a rollout, the context is updated and selects the operator for the next step.
In practice, each operator is approximated on a finite dictionary of observables, which gives the context-dependent matrices \(K(X_t)\) of Eq.~\ref{eq:continuous_koopman_finite}.

\refstepcounter{suppnote}
\subsection*{Supplementary Note \thesuppnote: Structure of rotation-equivariant forecasts} \label{sec:equivariant_structure}

This note explains why a rotation-equivariant model does not need to estimate the coordinate frame of its input.
Let $F:(\mathbb{R}^{D})^{L}\to\mathbb{R}^{D}$ map the columns $z_1,\ldots,z_L$ of a context $Z$ to a predicted vector, and suppose that $F(Qz_1,\ldots,Qz_L)=QF(z_1,\ldots,z_L)$ for all $Q\in O(D)$.
Every such map can be written as
\begin{equation}
    F(z_1,\ldots,z_L)=\sum_{j=1}^{L}c_j(H)\,z_j,
    \qquad
    H=Z^\top Z,\quad H_{ij}=z_i^\top z_j ,
    \label{eq:scalars_universal}
\end{equation}
with scalar coefficients $c_j$ that depend on the context only through its Gram matrix $H$ (Ref.~\citen{Villar2021scalars}; the invariance of the coefficients follows from the first fundamental theorem of invariant theory for the orthogonal group).
The coefficients are not unique when the columns are linearly dependent and need not be continuous where the rank of the context changes.
The forecast is thus a combination of the context's own columns, and all nonlinearity resides in rotation-invariant coefficients.
Both attention branches have this form explicitly.
With queries, keys and values as defined in Methods, and without their normalisation,
\begin{equation}
    \mathcal{F}(Z)=Z\,\Bigl[\tfrac{1}{\sqrt{r}}\,W^F_q{W^F_k}^{\!\top}H\,W^F_v\Bigr],
    \qquad
    \mathcal{S}(Z)=Z\,\Bigl[W^S_v\,\operatorname{Softmax}\!\bigl(\tfrac{1}{\sqrt{D}}{W^S_q}^{\!\top}H\,W^S_k\bigr)\Bigr],
\end{equation}
so that each branch multiplies the context from the time side by a coefficient matrix that is a function of $H$: linear in $H$ for the feature branch when queries and keys are not normalised, and nonlinear otherwise and for the sequence branch.
The same holds for the Gram-gated maps of the encoder and decoder (Eqs.~\ref{eq:equivariant_feature_encoder} and~\ref{eq:gram_sequence_encoder}).

The consequence of this construction is that the parameters of the network enter only through functions of inner products, on which two observers related by a rotation agree. 
The parameters are thus coordinate-free and the coordinates in which the forecast is expressed are supplied by the context. 
With an identity encoder, the forecast lies in the span of the columns of the context.
Delay coordinates enlarge this span, which is what allows nonlinear dynamics, and nonlinear relations between observables, to be represented.
The Gram-gated lift does not, because its outputs are combinations of its inputs, but it makes the coefficients nonlinear functions of the inner products.

\refstepcounter{suppnote}
\subsection*{Supplementary Note \thesuppnote: Relationship to extended dynamical mode decomposition} \label{sec:EDMD relation}

Our self-attention operators Eq. \ref{eq:attention_matrices} can be seen as a context-conditioned generalisation of extended dynamical mode decomposition (EDMD). 
EDMD estimates a finite-dimensional projection of the Koopman operator from pairs of lifted snapshots \cite{Williams2015}.
For a dictionary
\(\Phi(x)=(\phi_1(x),\ldots,\phi_D(x))^\top\), consider the data matrices
\begin{equation}
    Z_-
    =
    \left[
        \Phi(x_1),\ldots,\Phi(x_\ell)
    \right],
    \qquad
    Z_+
    =
    \left[
        \Phi(x_{2}),\ldots,
        \Phi(x_{\ell+1})
    \right]
    \in\mathbb{R}^{D\times \ell}.
\end{equation}
EDMD obtains the minimum-norm least-squares operator
\begin{equation}
    K_Z
    =
    \underset{K\in\mathbb{R}^{D\times D}}
    {\operatorname{argmin}}\,
    \left\|Z_+-KZ_-\right\|_F^2
    =
    Z_+Z_-^\dagger,
    \label{eq:edmd_feature_operator}
\end{equation}
where \((\cdot)^\dagger\) denotes the Moore--Penrose pseudoinverse.
Standard DMD corresponds to choosing the state coordinates themselves as the dictionary, whereas EDMD permits general fixed or learnt observables.

The same regression can be expressed in the dual, sequence-coordinate space by transposing the data matrices:
\begin{equation}
    A_Z
    =
    \underset{A\in\mathbb{R}^{L\times L}}
    {\operatorname{argmin}}\,
    \left\|Z_+^\top-AZ_-^\top\right\|_F^2
    =
    Z_+^\top(Z_-^\top)^\dagger.
    \label{eq:edmd_sequence_operator}
\end{equation}
Thus, \(K_Z\) acts on the \(D\)-dimensional dictionary coordinates, whereas \(A_Z\) acts on the \(L\) coordinates indexing the sampled sequence.
When the lifted evolution closes exactly on the sampled subspaces, the two representations satisfy the intertwining relation
\begin{equation}
    Z_+^\top
    =
    Z_-^\top K_Z^\top
    =
    A_ZZ_-^\top,
    \label{eq:edmd_intertwining}
\end{equation}
and hence
\begin{equation}
    A_Z
    =
    Z_-^\top K_Z^\top(Z_-^\top)^\dagger.
\end{equation}

These two representations transform differently under a change of dictionary coordinates.
Suppose that two lifted observations are related over the paired contexts by an orthogonal transformation \(Q\in O(D)\),
\begin{equation}
    Z_-^y=QZ_-^x,
    \qquad
    Z_+^y=QZ_+^x.
\end{equation}
Using \((QZ)^\dagger=Z^\dagger Q^\top\), the feature-space EDMD matrices are related by orthogonal conjugation:
\begin{equation}
    K_y
    =
    Z_+^y(Z_-^y)^\dagger
    =
    QK_xQ^\top.
    \label{eq:edmd_conjugation}
\end{equation}
By contrast, the corresponding sequence-space matrices are invariant:
\begin{align}
    A_y
    &=
    (Z_+^y)^\top
    \left[(Z_-^y)^\top\right]^\dagger\\
    &=
    (Z_+^x)^\top Q^\top Q
    (Z_-^x{}^\top)^\dagger
    =
    A_x.
    \label{eq:dual_edmd_invariance}
\end{align}
Note that this invariance requires that the coordinate frame changes little over the prediction interval, \(Q_+\simeq Q_-\).

The two attention branches of DMDFormer reproduce these transformation laws.
Looking at the definitions in Eq. \ref{eq:attention_matrices}, we see that the feature attention score has an outer product structure, which transforms by conjugation,
\begin{equation}
    A_F:=q_Fk_F^\top \quad A_F(QZ)=QA_F(Z)Q^\top,
\end{equation}
analogous to the feature-space EDMD matrix \(K_Z\), whereas the sequence attention has an inner product structure that is invariant,
\begin{equation}
    A_S:= q_S^\top k_S \quad A_S(QZ)=A_S(Z),
\end{equation}
analogously to the dual matrix \(A_Z\).
Unlike EDMD, however, these attention matrices are not constrained to be adjoint operators, which would require paired present and future snapshots to take pseudo-inverses (Eq. \ref{eq:dual_edmd_invariance}). 
Instead, they are learnt, context-dependent functions of the input context and can therefore be evaluated without access to \(Z_+\) during inference.

\refstepcounter{suppnote}
\subsection*{Supplementary Note \thesuppnote: Benchmarking zero-shot forecasts on the Lorenz system against foundation models} \label{sec:zero-shot benchmark}

We assess forecast quality with two measures. Geometric agreement between true and forecast attractors is quantified by a state-space Kullback--Leibler divergence, $D_{\mathrm{stsp}}$, between the distributions of true and generated trajectory points. It is estimated by partitioning the state space into $K = m^N$ bins ($m$ bins per dimension, $N$ the system dimension) and using the relative frequencies of trajectory visits,
\begin{equation}
  D_{\mathrm{stsp}} \approx \sum_{i=1}^{K} \hat{p}_{\mathrm{true};i} \log \frac{\hat{p}_{\mathrm{true};i}}{\hat{p}_{\mathrm{gen};i}} .
\end{equation}
We use $m = 30$ by default, $m = 5$ for the Lorenz system and $m = 20$ for the empirical time series, with trajectories of $T = 10{,}000$ time steps to ensure a steady-state distribution. 

Agreement in long-term temporal dynamics is quantified by the Hellinger distance between power spectra,
\begin{equation}
  H\bigl(F(\omega), G(\omega)\bigr) = \sqrt{1 - \int_{-\infty}^{\infty} \sqrt{F(\omega)\,G(\omega)}\, d\omega} \;\in [0, 1] .
\end{equation}
Spectra are computed per dimension via FFT, smoothed with a Gaussian kernel ($\sigma = 20$ for the benchmark systems, $\sigma = 2$ for the short empirical series), normalized, and truncated at the noise-dominated high-frequency tail. The aggregated distance $D_H$ is the average over all dimensions.

The forecast horizon is quantified by the number of time units that the forecast trajectories stay within 0.5 standard deviations of the mean value.

\newpage
\section*{Supplementary tables}

\begin{table}[h]
\centering
\caption{\textbf{Network hyperparameters}}
\label{tab:parameters}
\scriptsize
\setlength{\tabcolsep}{2.6pt}
\renewcommand{\arraystretch}{0.94}
\begin{tabular}{@{}p{2.5cm}p{2.0cm}p{2.0cm}p{2.05cm}p{2.05cm}@{}}
\toprule
 & \textbf{van der Pol} (Fig.~\ref{figure_2}) & \textbf{Duffing}\newline (Supp. Fig.~\ref{supp_figure_4}) & \textbf{Electricity} (Fig.~\ref{figure_3}) & \textbf{Hippocampus} (Fig.~\ref{figure_5}) \\
\midrule
Context $\ell$ & 100 & 100 & 100 & 100 \\
Feature map ($D$) & identity (30) & Gram-gated (18) & Gram-gated (15) & Gram-gated (45) \\
Sequence map ($L$; width) & identity (100) & Gram-gated (30; 64) & Gram-gated (30; 64) & Gram-gated (50; 128) \\
Propagator & feat. attn. & feat attn. & feat./seq. attn. & feat./seq. attn. \\
Parameters & 40,000 & 854,143 & 857,743 & 2,001,227 \\
Input noise (s.d.) & 0 & 0.08 & 0 & 0 \\
Training horizon $\mathcal{T}$ & 2 & 1 & 2 & 2  \\
Batch size & 64 & 64 & 64 & 64  \\
Learning rate & $10^{-3}$  & $10^{-3}$ & $10^{-3}$ & $10^{-3}$  \\
Epochs & 100 & 50 & 50 & 100 \\
\bottomrule
\end{tabular}

\vspace{0.6em}
\begin{tabular}{@{}p{3.6cm}p{3.9cm}p{3.9cm}p{3.9cm}@{}}
\toprule
 & \textbf{Lorenz} (Fig.~\ref{figure_4}) & \textbf{R\"ossler} (Fig.~\ref{figure_1}a,b) & \textbf{Arousal} (Fig.~\ref{figure_6}) \\
\midrule
Normalisation & whitened ($\epsilon=0.1$) & whitened ($\epsilon=0.1$) & whitened ($\epsilon=0.1$) \\
Context $\ell$ & 100 & 100 & 40 \\
Feature map ($D$) & identity (120) & identity (60) & identity (20) \\
Sequence map ($L$; width) & Gram-gated (100; 256) & Gram-gated (100; 256) & Gram-gated (40; 64) \\
Propagator ($p$/layers/heads) & 128 / 2 / 4 & 128 / 2 / 4 & 64 / 1 / 4 \\
Parameters & 5,484,621 & 5,484,621 & 258,481 \\
Input noise (s.d.) & 0.08 & 0.25 & 0.02 \\
Training horizon $\mathcal{T}$ & 10 & 10 & 4 \\
Epochs (first stage) & up to 120 & up to 120 & 40 \\
Second stage (epochs; unroll length; learning rate) & 60; 8 to 160 samples; $2\times10^{-4}$ & 60; 8 to 213 samples; $2\times10^{-4}$ & 12; 8 to 300 samples; $2\times10^{-4}$ \\
\bottomrule
\end{tabular}
\end{table}

\newpage
\section*{Supplementary figures}

\begin{figure}[h!]
    \centering
    \includegraphics[width=\textwidth]{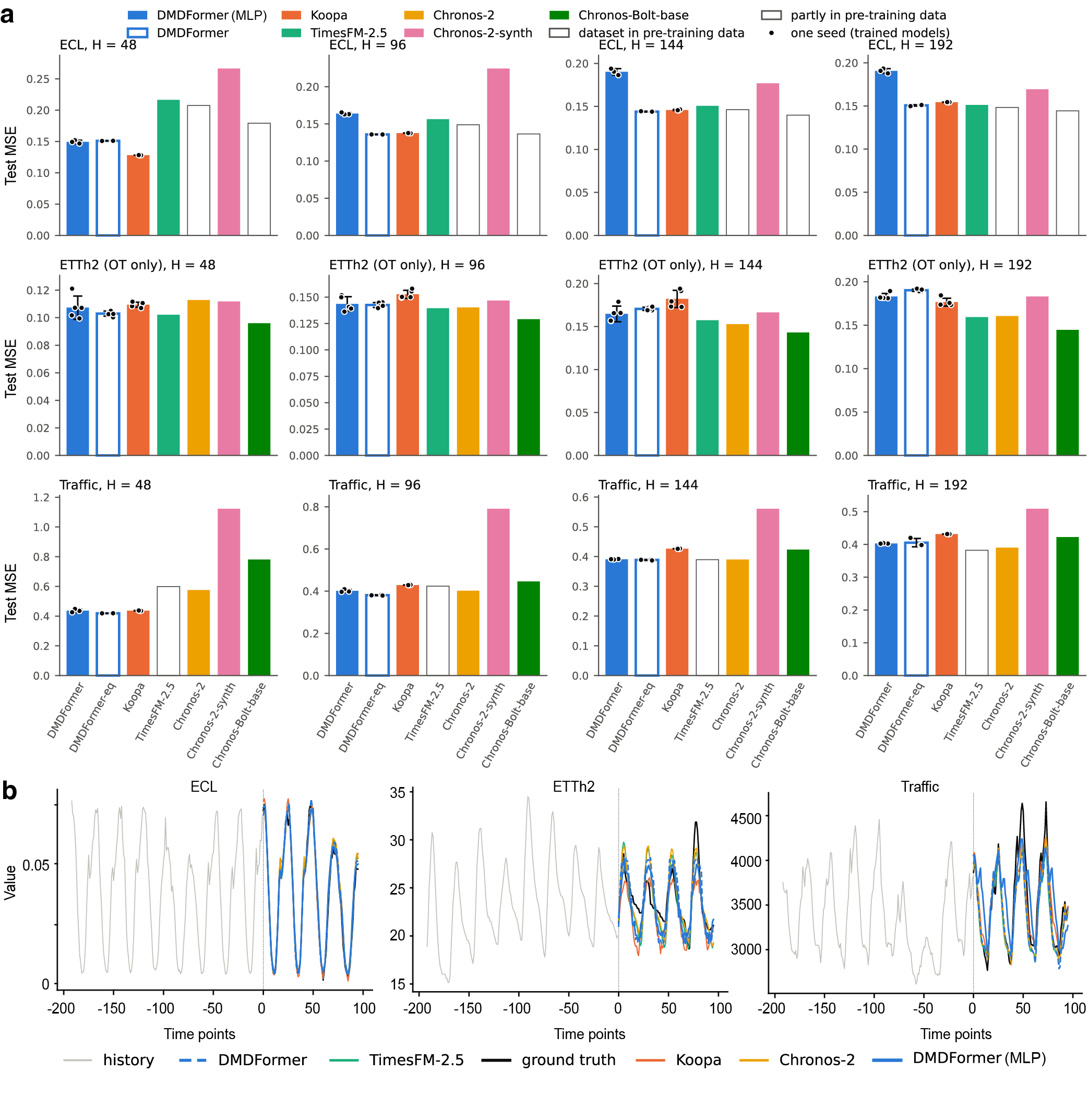}
    \caption{\textbf{Benchmarking on standard time-series prediction tasks} 
    DMDFormer, DMDFormer with MLP encoder, Koopa and four zero-shot foundation models TimesFM-2.5, Chronos-2, Chronos-2-synth, pre-trained on synthetic data only, and Chronos-Bolt-base on ECL, ETTh2 and Traffic datasets. The context of each model was fixed at twice the prediction horizon. 
    \textbf{a} Test error. Rows: ECL (321 channels) ETTh2 (channels), Traffic (862 channels). Columns: forecast horizon $48, 96, 144, 192$ steps. Each bar is the test mean squared error (MSE), averaged over all test windows and channels. For the trained models (DMDFormer, DMDFormer (MLP) and Koopa), bars and error bars are the mean and std over five training seeds (dots). Hatching marks a dataset contained in a checkpoint's pre-training data: dense hatching, the full dataset (TimesFM-2.5 on Traffic; Chronos-Bolt-base on ECL); sparse hatching, part of it (Chronos-2 on ECL).
    \textbf{b}--\textbf{d} Example test forecasts at $96$-step horizon. Each panel shows one channel at one forecast origin.
    }
    \label{supp_figure_1}
\end{figure}

\begin{figure}[h!]
    \centering
    \includegraphics[width=0.5\textwidth]{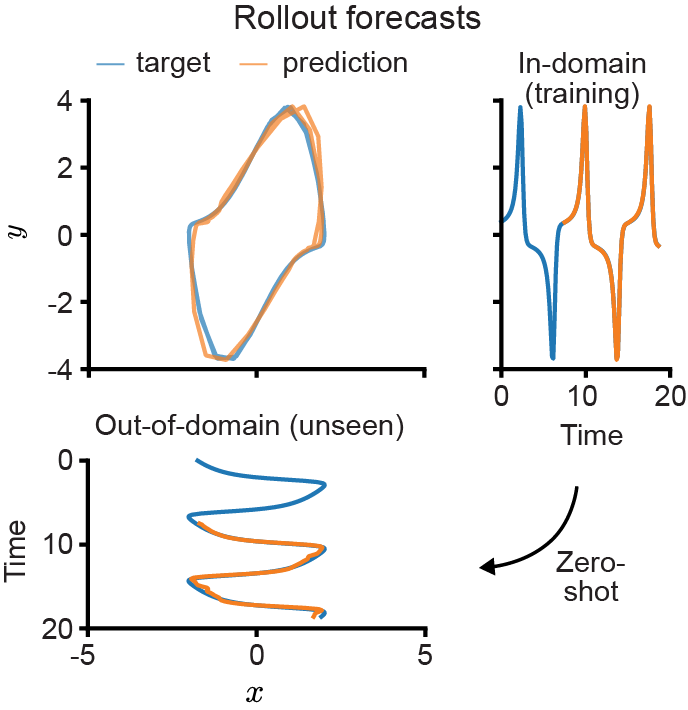}
    \caption{\textbf{Rollout forecasts on unseen views of the van der Pol system}
    }
    \label{supp_figure_2}
\end{figure}

\begin{figure}[h!]
    \centering
    \includegraphics[width=\textwidth]{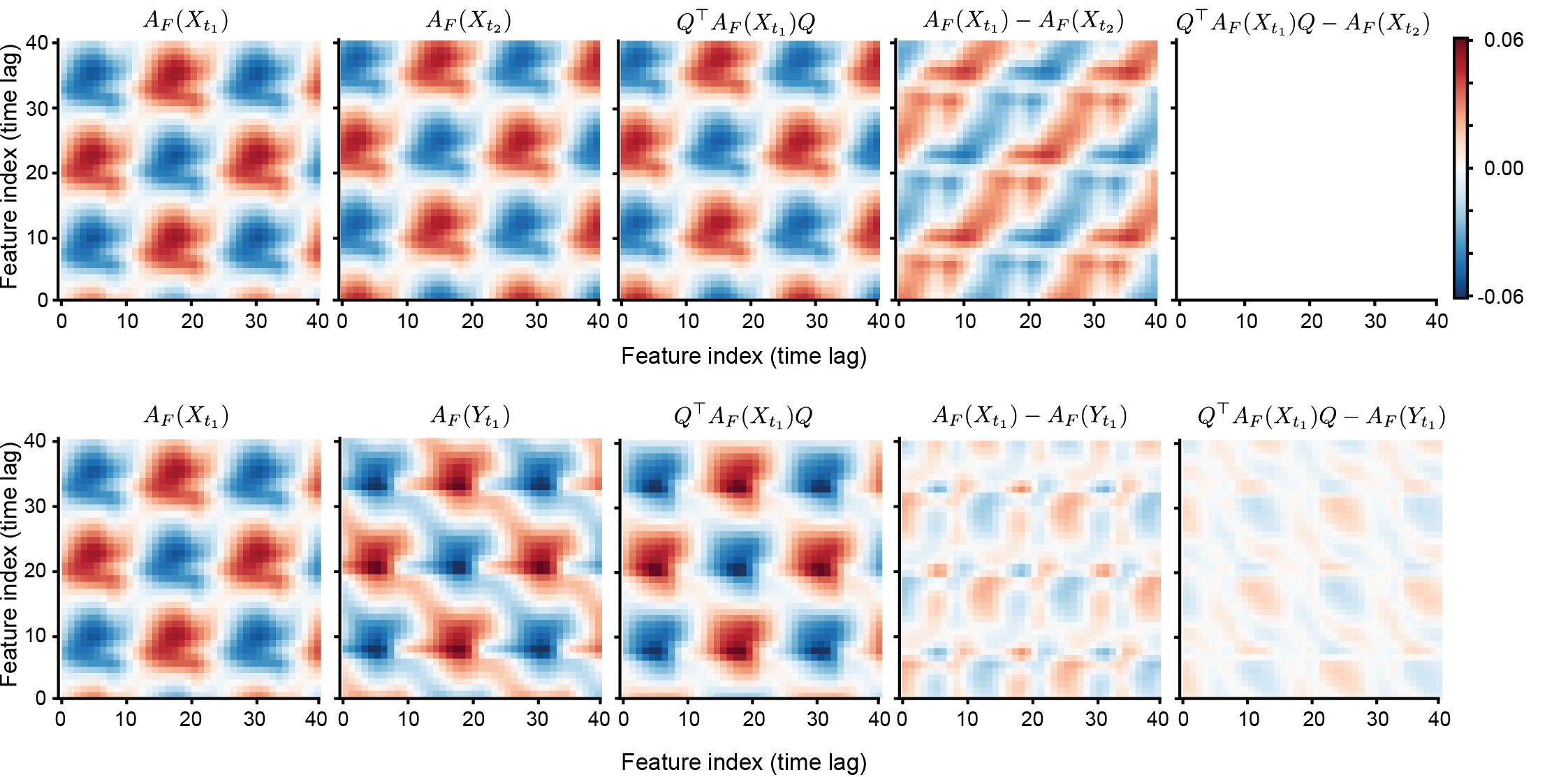}
    \caption{\textbf{Orthogonal conjugation of feature-attention operators across time points}
    }
    \label{supp_figure_3}
\end{figure}

\begin{figure}[tbp]
    \centering
    \includegraphics[width=\textwidth]{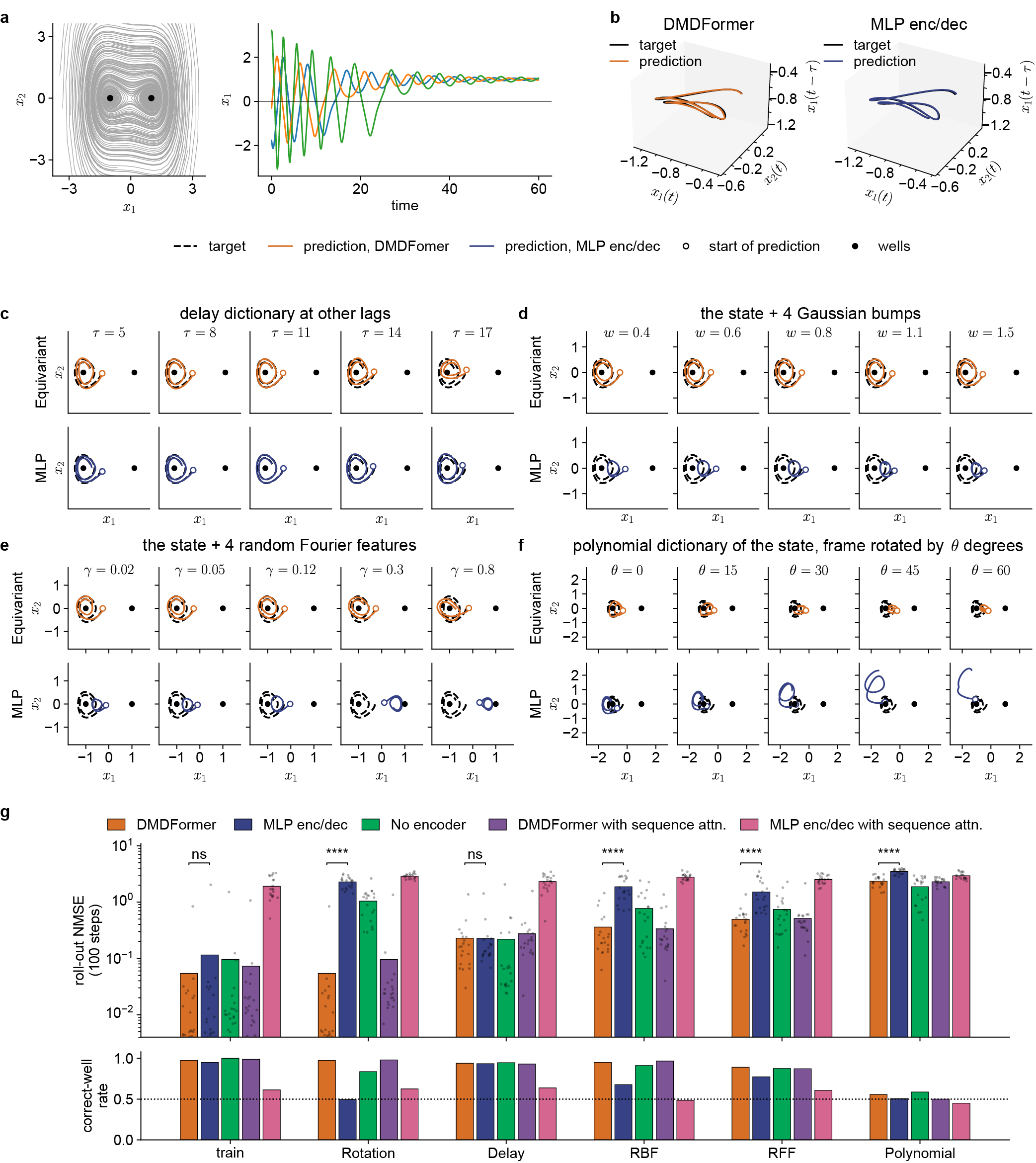}
    \caption{\textbf{Forecasting the damped Duffing oscillator in unseen representations.}
    \textbf{a} Phase portrait (left; dots, the two stable equilibria) and $x_1(t)$ for three trajectories (right) of the unforced Duffing oscillator.
    \textbf{b} Rollout forecasts of 100 samples from a held-out trajectory for the MLP-encoder network (MLP, multilayer perceptron; first three out of six coordinates shown).
    \textbf{c}--\textbf{f} Forecasts of the same trajectory, with all parameters fixed, in representations not seen in training: delay coordinates with other lags (\textbf{c}), Gaussian radial basis functions (\textbf{d}), random Fourier features (\textbf{e}) and polynomial features of the rotated state (\textbf{f}). Forecasts (colour) and true trajectory (dashed); open circles, start of the forecast. 
    \textbf{g} Top: forecast error in the training representation for DMDFormer and four MLP-encoder networks (as in Fig.~\ref{figure_5}g). Bars, mean over 20 held-out trajectories; dots, held-out trajectories ($n=20$).  Two-sided paired Wilcoxon signed-rank test between DMDFormer and the MLP-encoder networks over held-out trajectories (ns, $P\ge0.05$; ****, $P<10^{-4}$). Bottom: fraction of forecasts that settle in the correct well (dotted line, chance). One trained network per architecture.
    }
    \label{supp_figure_4}
\end{figure}

\begin{figure}[tbhp]
    \centering
    \includegraphics[width=\textwidth]{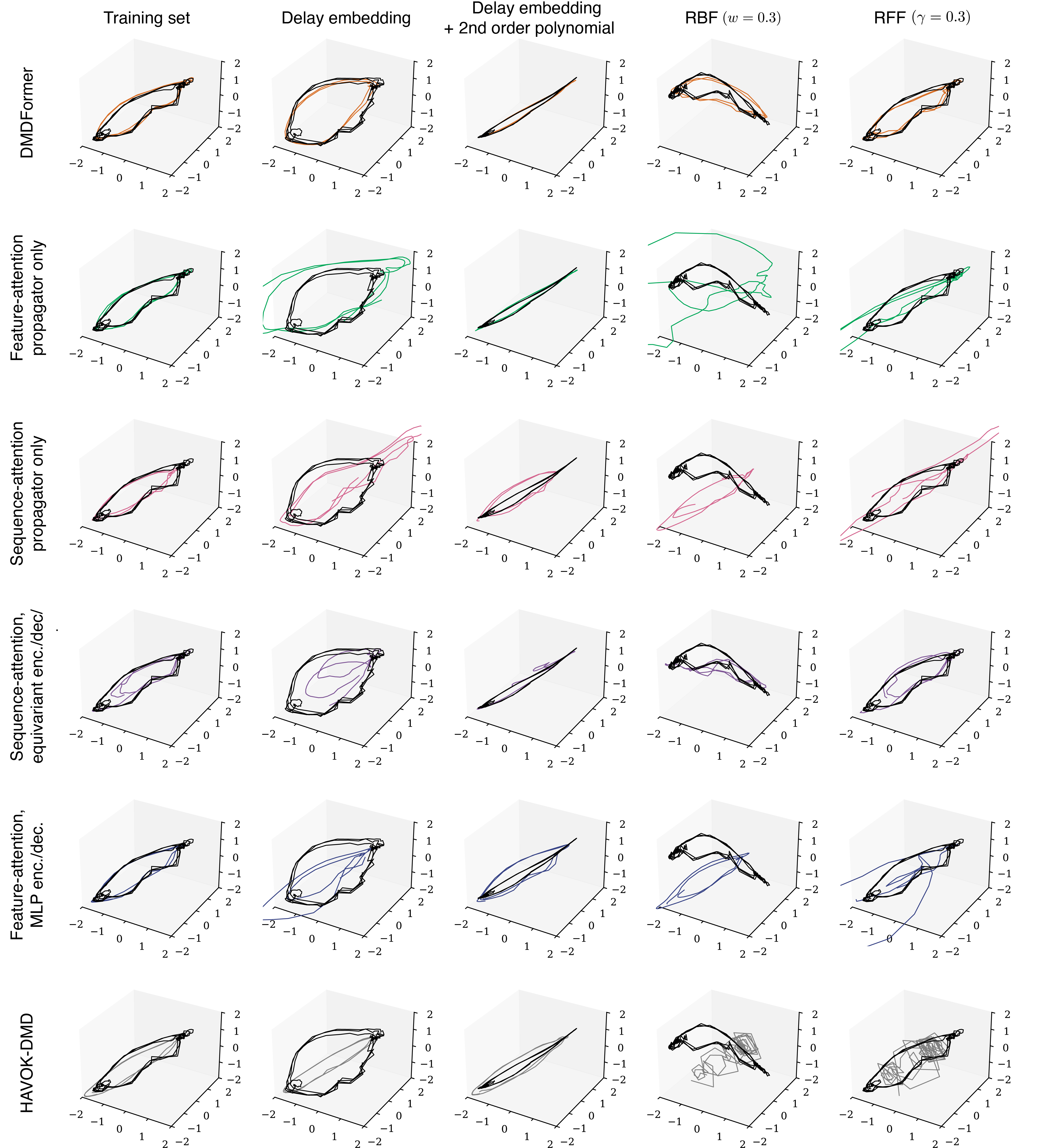}
    \caption{\textbf{Forecasting unseen embeddings of the electricity consumption dataset} Rows show different encoder-propagator-decoder architectures and the HAVOK-DMD method (\(m=24\)). Columns show the training set and different embedding methods: delay embedding (\(m=4,k=3\)), delay embedding (\(m=2,k=3\)) with second-order polynomial, radial basis function (RBF) embedding (\(w=0.3\)), and random Fourier features (RFF, \(\gamma=0.25\)). Black lines show the ground truth, while coloured lines show the rollout forecast of the given method. 
    }
    \label{supp_figure_5}
\end{figure}

\begin{figure}[h]
    \centering
    \includegraphics[width=\textwidth]{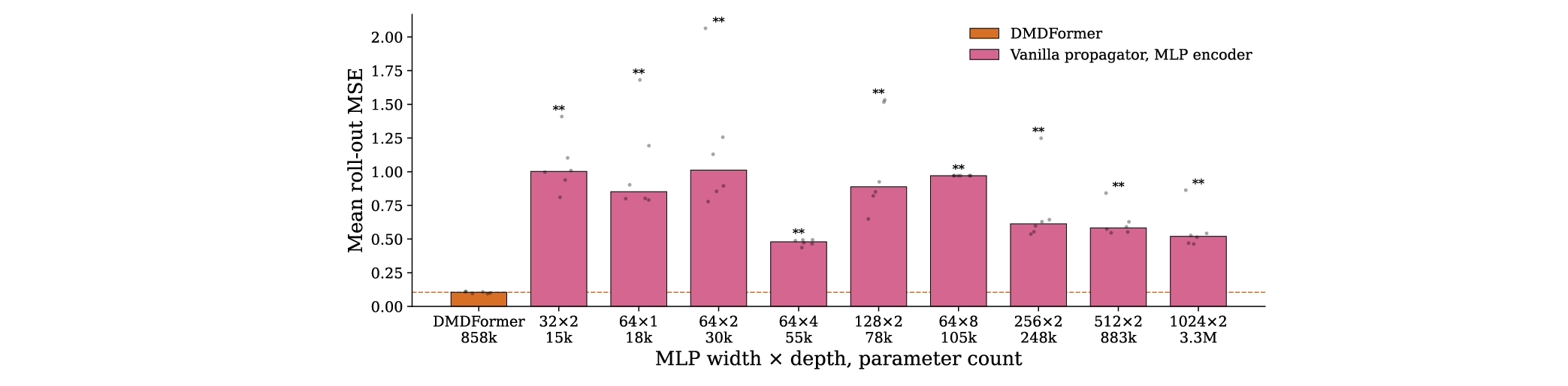}
    \caption{\textbf{Parameter count does not explain DMDFormer's transfer to unseen feature embeddings.}
    Mean roll-out mean-squared error (MSE) on the electricity-consumption series for DMDFormer (left bar) and for a vanilla propagator with MLP encoder and decoder (remaining bars). The vanilla models vary only in MLP width (hidden dimension) $\times$ depth (number of layers). Training is identical for all models: one trajectory of 5{,}000 time steps in a standardised five-dimensional delay embedding (unit delay), context window of 100 steps, 15 latent features, 30 hidden time tokens, 50 epochs, learning rate $10^{-3}$. Each model has six independently trained replicates rolled out for 100 steps from 8 evenly spaced 100-step context windows. Bars show the median over replicates and dots show individual replicates.
    Stars give two-sided Mann--Whitney $U$ tests of each vanilla model against DMDFormer ($n=6$ versus $n=6$): $^{**}P<0.01$. Every comparison reaches $P=0.0022$, the smallest value possible at this sample size.
    No vanilla model comes within a factor of four of DMDFormer.
    }
    \label{supp_figure_6}
\end{figure}

\begin{figure}[h]
    \centering
    \includegraphics[width=\textwidth]{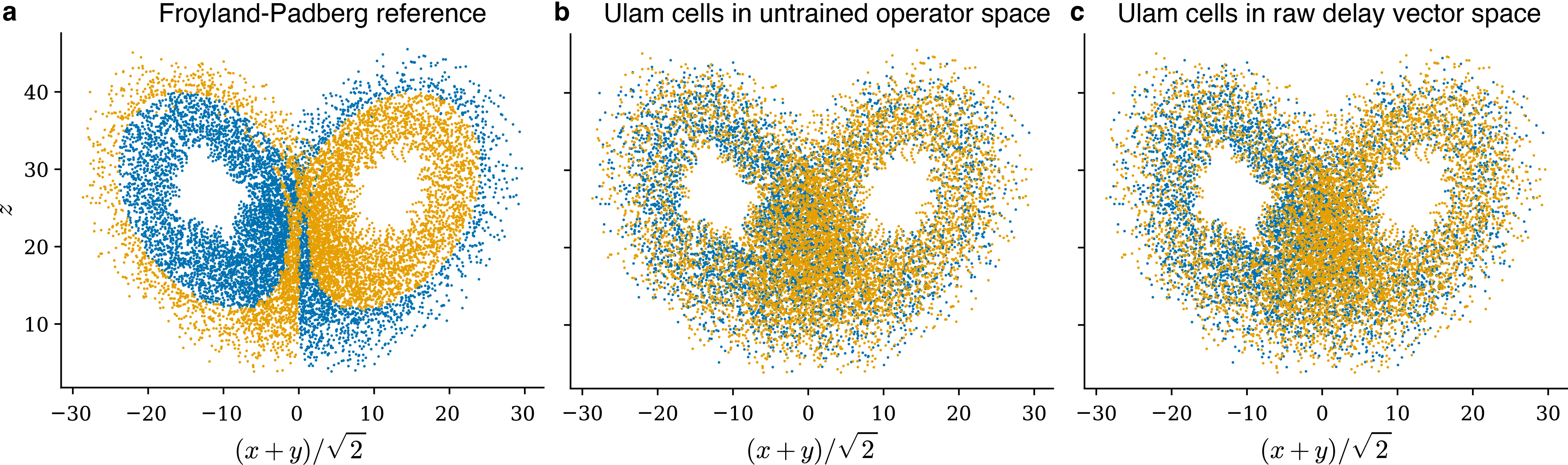}
    \caption{\textbf{Partitioning of the Lorenz attractor based on Ulam's method and clustering the operator space.}
    \textbf{a} Ulam's method recovers the almost-invariant sets, but not the clustering of the operator space of untrained operators or delay coordinates \textbf{b}-\textbf{c}.
    }
    \label{supp_figure_7}
\end{figure}

\begin{figure}[h]
    \centering
    \includegraphics[width=\textwidth]{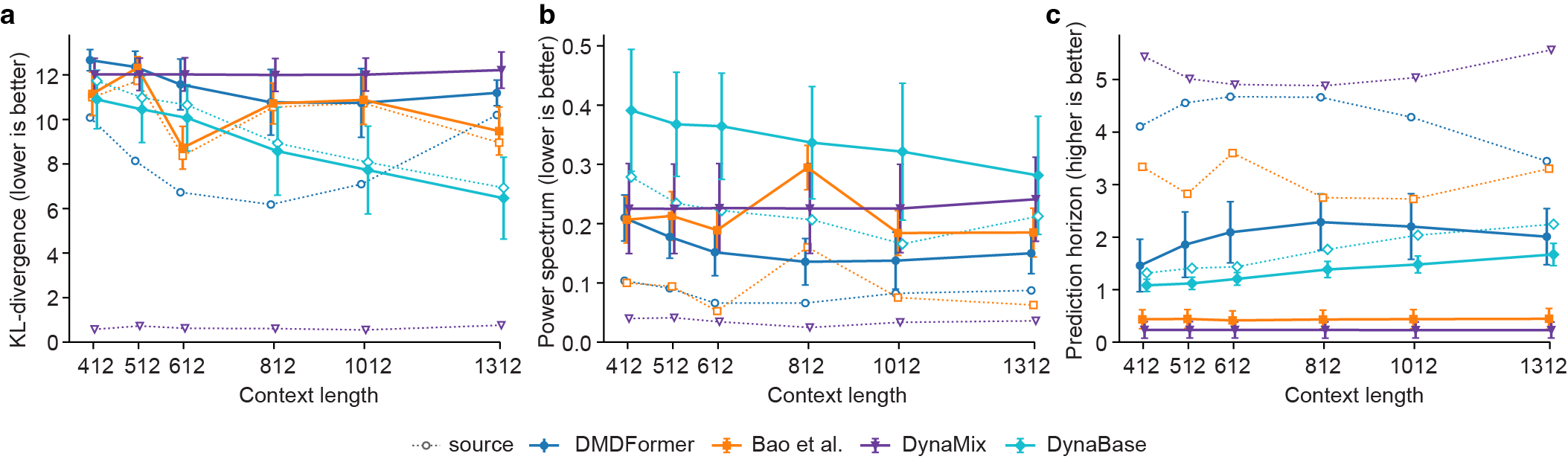}
    \caption{\textbf{Benchmarking zero-shot forecasts against time-series forecasting models}
    We compared DMDFormer against two foundation models DynaMix \cite{hammer2025} and DynaBase \cite{Hemmer2026dynabase}, which have state-of-the-art performance on chaotic systems. We also compared to a third transformer model \cite{bao2026}, which generalise through learning of a dynamical operator in-context. The metrics used assess the distributional closeness of forecast and true attractor, the similarity of their waveforms based on their power spectrum and the short-term forecast fidelity. See Supplementary Note \ref{sec:zero-shot benchmark} for details. 
    }
    \label{supp_figure_8}
\end{figure}

\begin{figure}[h]
    \centering
    \includegraphics[width=\textwidth]{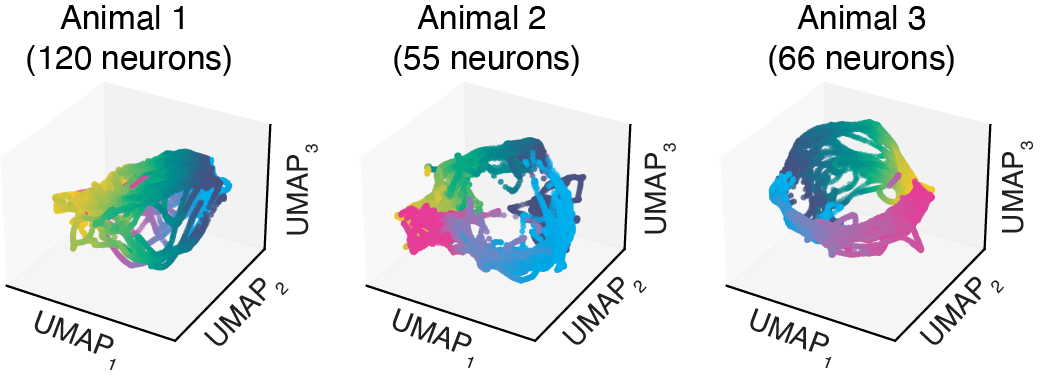}
    \caption{\textbf{UMAP embeddings of the neural population firing rates of three rats during the linear track task}
    }
    \label{supp_figure_9}
\end{figure}

\begin{figure}[h]
    \centering
    \includegraphics[width=\textwidth]{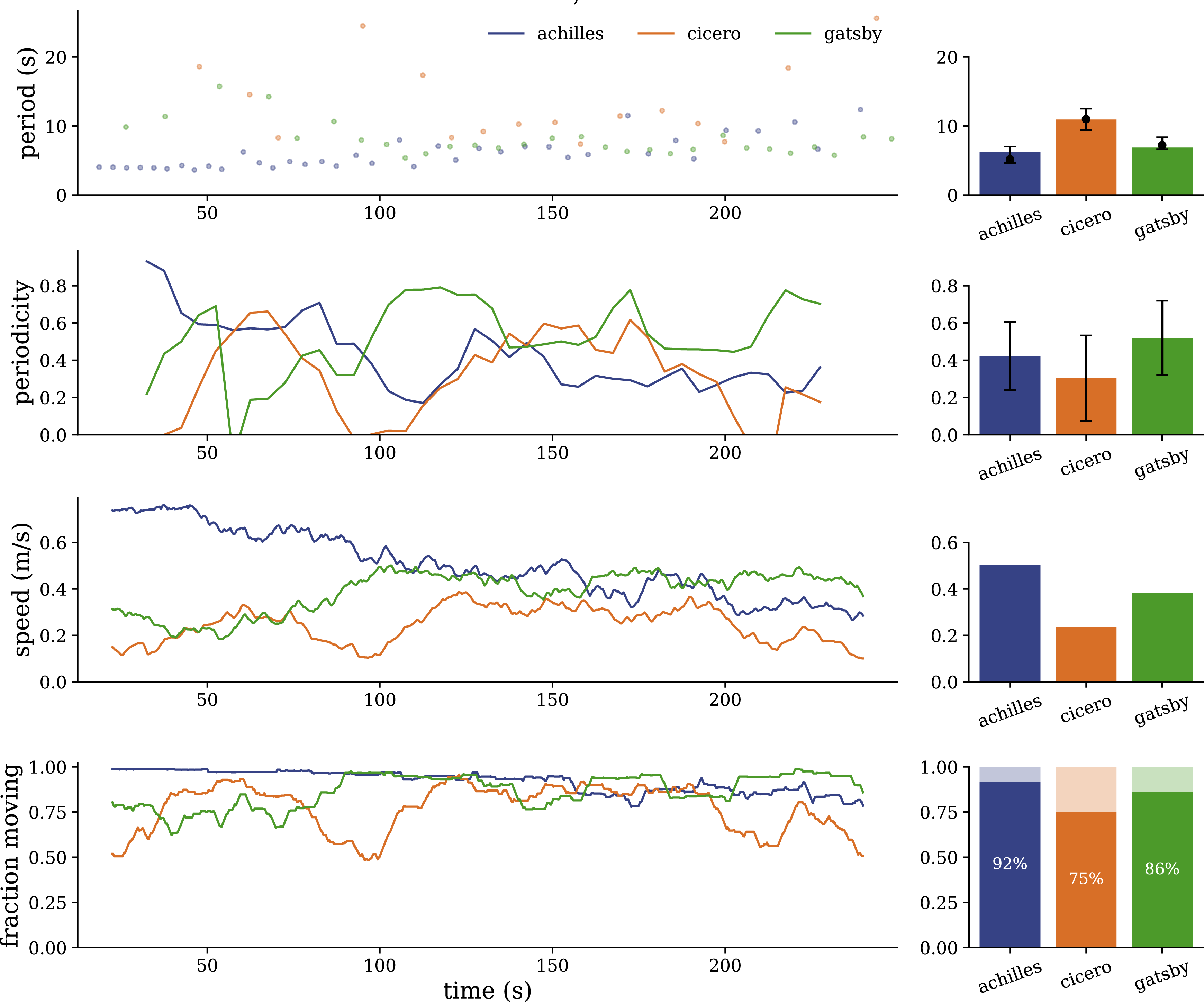}
    \caption{\textbf{Behavioural metrics for the linear track task}
    }
    \label{supp_figure_10}
\end{figure}

\begin{figure}[tbhp]
    \centering
    \includegraphics[width=\textwidth]{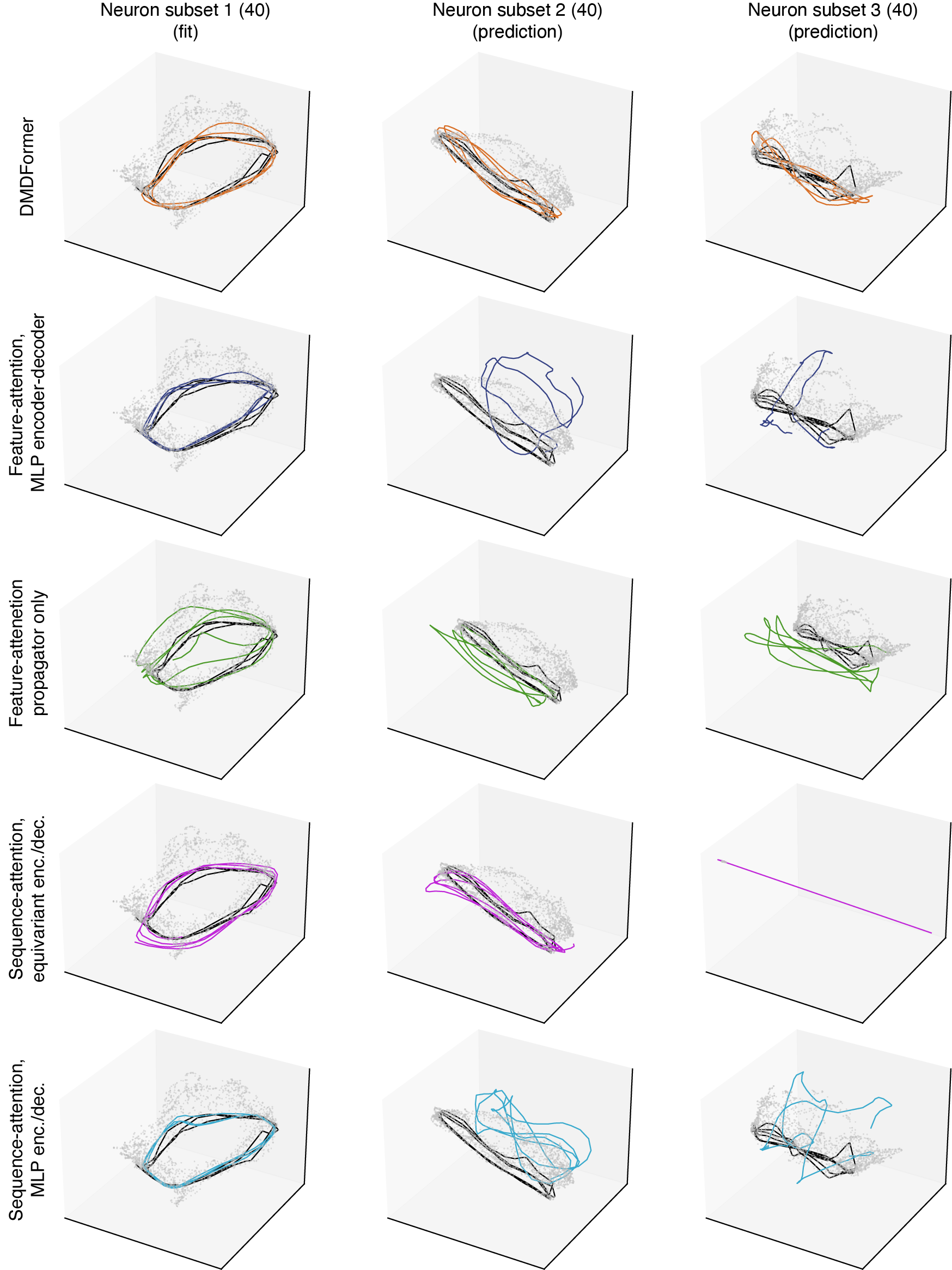}
    \caption{\textbf{Forecasting the firing rates of unseen neuron populations in the rat linear track task}
    Rows show different encoder-propagator-decoder architectures. Columns show different non-overlapping subsets of neurons.
    }
    \label{supp_figure_11}
\end{figure}

\begin{figure}[tbhp]
    \centering
    \includegraphics[width=\textwidth]{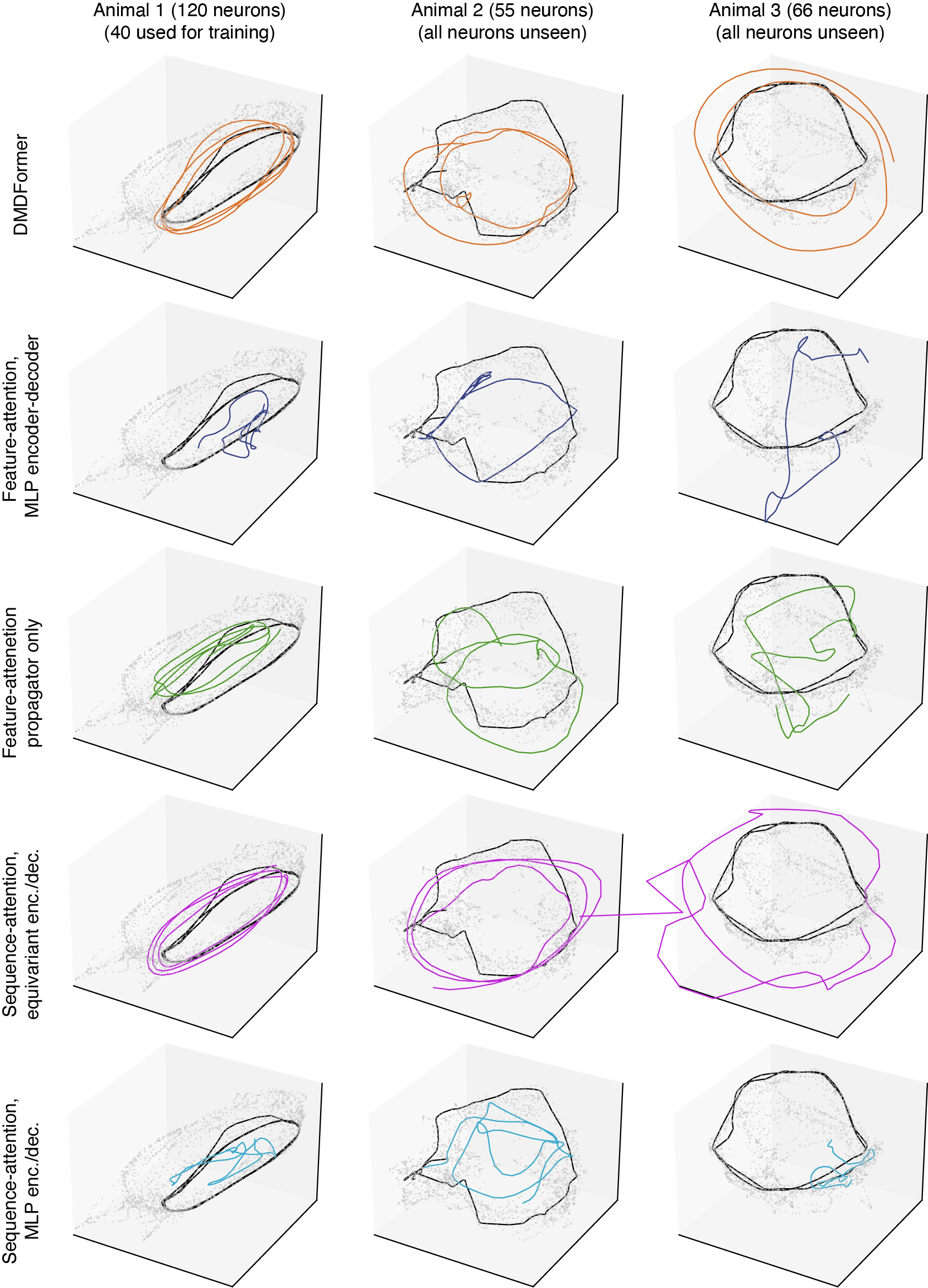}
    \caption{\textbf{Forecasting the firing rates of hippocampal neurons in unseen animals in the rat linear track task}
    Rows show different encoder-propagator-decoder architectures. Columns show different animals. All panels represent out-of-distribution predictions.
    }
    \label{supp_figure_12}
\end{figure}

\begin{figure}[tbhp]
    \centering
    \includegraphics[width=\textwidth]{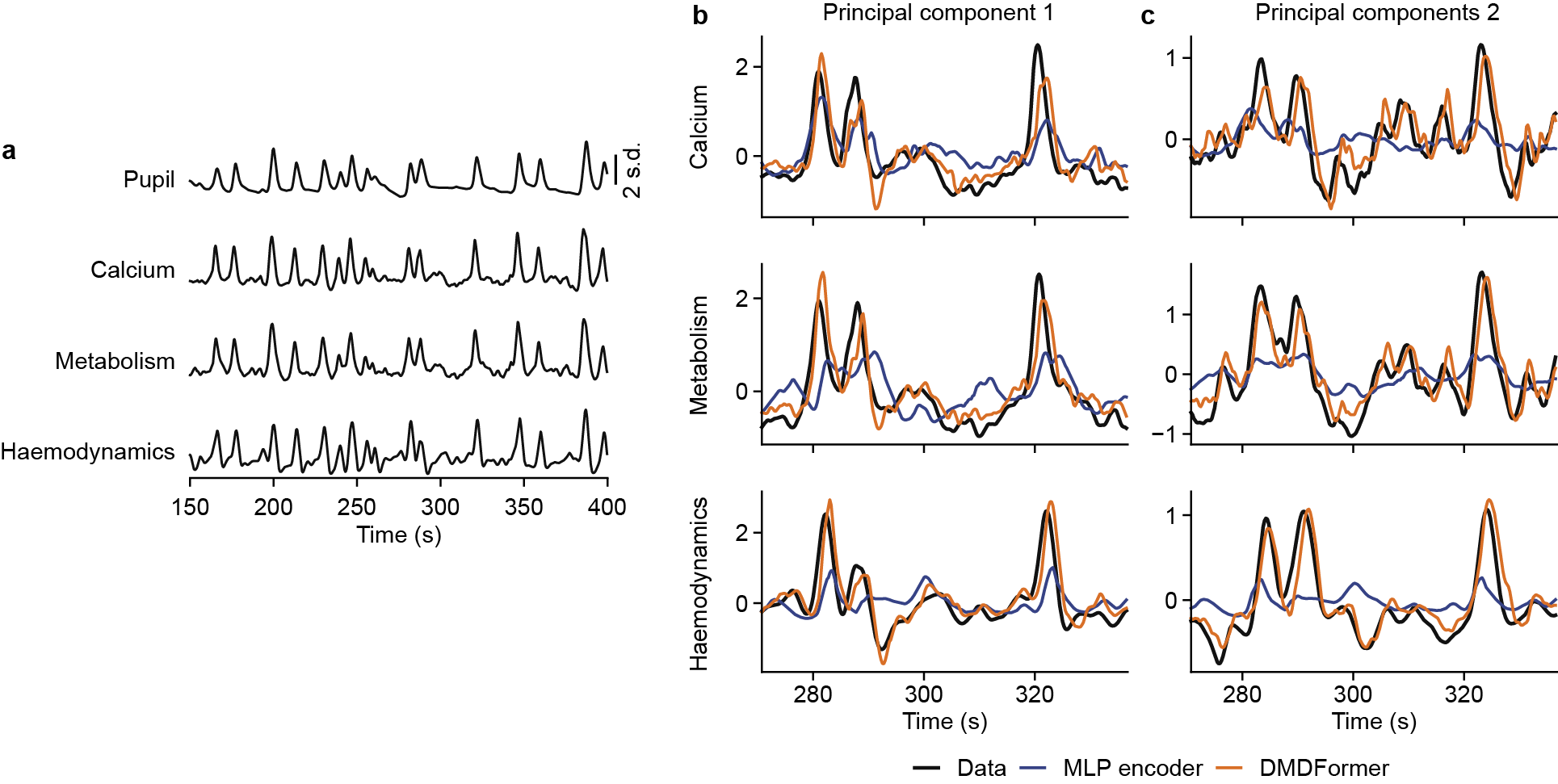}
    \caption{\textbf{Forecasting in different principal components of the pupil and cortex-wide dynamics}
    }
    \label{supp_figure_13}
\end{figure}

\end{document}